\PassOptionsToPackage{table}{xcolor}

\documentclass{article} 
\usepackage{iclr2027_conference,times}

\usepackage{amsmath,amsfonts,bm}

\def\eqref#1{equation~\ref{#1}}
\def\1{\bm{1}}

\DeclareMathAlphabet{\mathsfit}{\encodingdefault}{\sfdefault}{m}{sl}
\SetMathAlphabet{\mathsfit}{bold}{\encodingdefault}{\sfdefault}{bx}{n}

\usepackage{hyperref}
\usepackage{url}
\usepackage{graphicx}
\usepackage{booktabs}
\usepackage{multirow}
\usepackage{amssymb}
\usepackage{amsthm}
\newtheorem{proposition}{Proposition}
\usepackage{caption}
\usepackage{xcolor}
\usepackage{algorithm}
\usepackage{algpseudocode}

\title{GRAPE: Rethinking the Velocity Field and Integration for Inversion-Free Flow Editing}

\author{Useok Choi, Sunyoung Jung \& Seong Jae Hwang\thanks{Corresponding author.} \\
Department of Artificial Intelligence \\
Yonsei University, Seoul, Republic of Korea \\
\texttt{\{useok03,sunyoungj,seongjae\}@yonsei.ac.kr}
}

\iclrfinalcopy
\begin{document}

\maketitle

\begin{figure}[h]
    \centering
    \includegraphics[width=\linewidth]{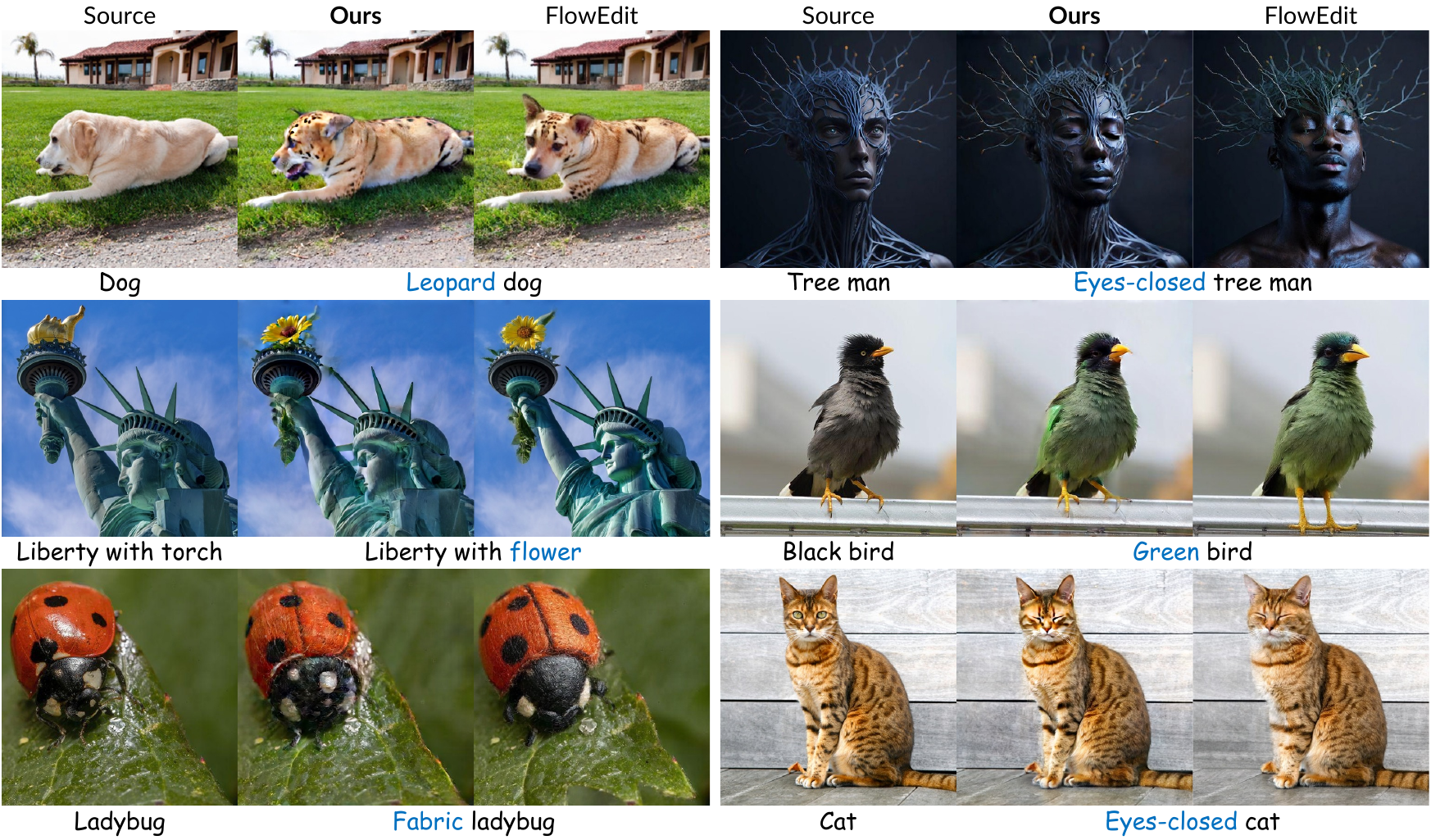}
        \caption{\textbf{GRAPE enables targeted edits while preserving unrelated image content.} Examples show the source image, FlowEdit~\citep{kulikov2025flowedit} with 132 NFEs, and GRAPE with 30 NFEs.}
    \label{fig:placeholder}
\end{figure}

\begin{abstract}
Recent inversion-free image editing methods use velocity differences from pretrained flow models but often introduce changes beyond the requested attributes. We revisit how these editing velocities are constructed and integrated across noise levels. Evaluating source- and target-conditional velocities at distinct noisy states mixes the response to the condition change with a denoising response to the state difference, potentially altering content that should be preserved. We construct a gradient-aligned field by evaluating both conditions at a shared noisy observation of the current edit. Under population-optimal velocities, this field is proportional to the target-to-source log-density-ratio gradient. We further observe that standard integration concentrates editing progress in late, low-noise steps. To compensate for this mismatch between noise-schedule progression and clean-state progress, we introduce progress-adaptive integration. Our method, GRAPE (Gradient-Aligned, Progress-adaptive Editing), combines these two components for training-free and inversion-free editing. Across three flow backbones on PIE-Bench, GRAPE consistently improves the trade-off between target alignment and source preservation and retains this advantage under substantially reduced inference budgets. Project page: \url{https://useok-choi.github.io/GRAPE/}
\end{abstract}

\section{Introduction}

Text-guided image editing aims to modify the attributes specified by a user while preserving the remaining content of the source image~\citep{meng2022sdedit,hertz2023prompt,tumanyan2023plug}. Pretrained diffusion and flow models enable training-free editing through their learned visual and semantic priors~\citep{ho2020denoising,song2021score,rombach2022high,lipman2023flow,liu2023flow,esser2024scaling}. 
Conventional inversion-based methods first invert the source image into its corresponding noise and then regenerate it under the target condition~\citep{song2021denoising,mokady2023null,cao2023masactrl,rout2025semantic,wang2025taming,avrahami2025stable,xie2025dnaedit}. This inversion and regeneration process incurs additional computational cost and may introduce reconstruction errors~\citep{wallace2023edict,ju2024pnp}. These limitations have motivated inversion-free methods that directly update the input image without mapping it to noise~\citep{xu2024inversion,kulikov2025flowedit}.

\begin{figure}[t]
    \centering
    \includegraphics[width=\linewidth]{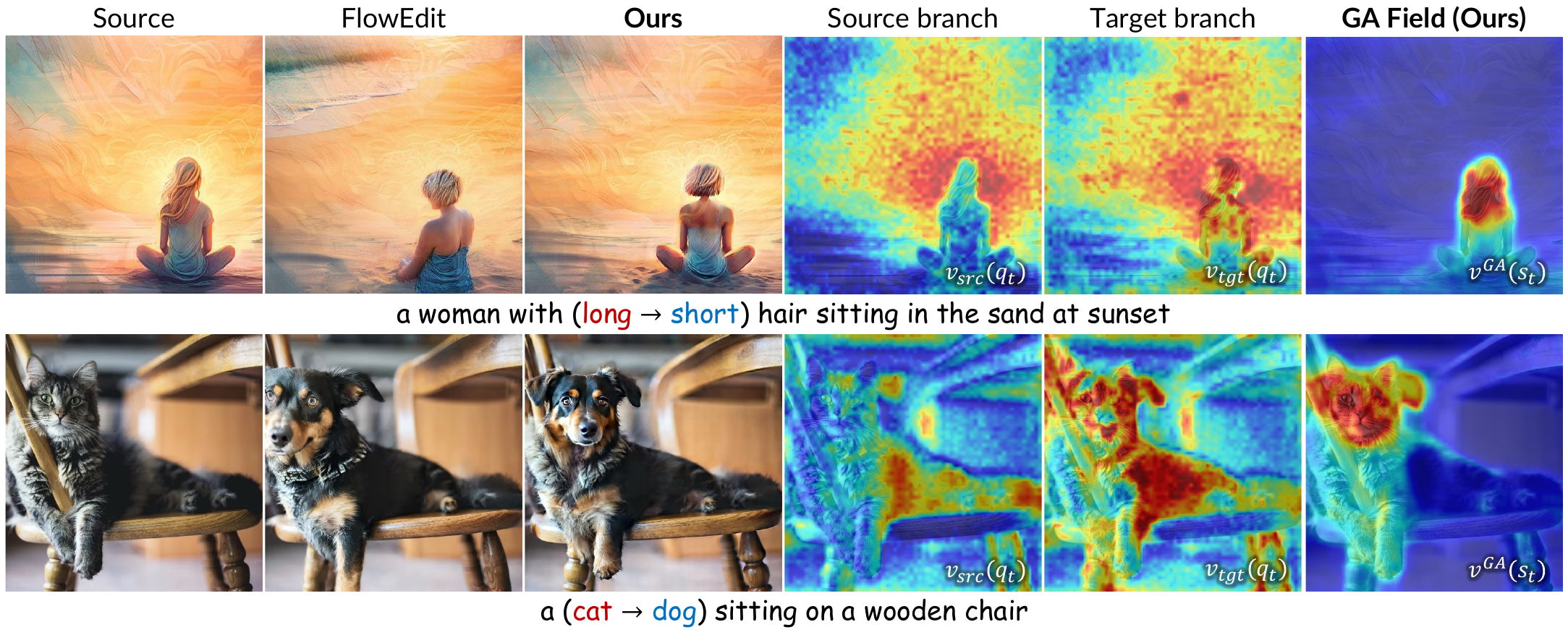}
    \caption{
        \textbf{Unintended changes and accumulated velocity responses.}
        FlowEdit evaluates the source and target velocities at distinct noisy
        observations $q_i$ and $p_i$, respectively, producing responses in regions
        that should be preserved and unintended changes in orientation and background.
        The gradient-aligned (GA) field evaluates both conditions at $s_i$, a shared
        noisy observation of the current edit, yielding more localized responses
        and better preservation. Heatmaps accumulate response magnitudes over all
        steps. Adaptive integration is disabled.
    }
    \label{fig2}
\end{figure}

FlowEdit~\citep{kulikov2025flowedit}, a representative inversion-free approach, keeps the clean editing state and updates it using the difference between source- and target-conditioned predictions. The two branches are evaluated at different noisy observations constructed at progressively lower noise levels. 
Subsequent work has addressed complementary aspects of inversion-free editing, including source consistency, edit-strength control, and velocity correction~\citep{kim2026flowalign,endo2026flowslider,beaudouin2026delta}. 
Despite these advances, these methods can still alter content beyond the requested edit, compromising preservation of the remaining source content.
In Figure~\ref{fig2}, a request to shorten the person's hair also changes their seated orientation and the surrounding background, although the instruction specifies neither change.

To understand these unintended changes, we examine the evaluation states of the two conditional velocities used to construct the editing direction. A flow model’s conditional velocity specifies the local direction of transport from a noisy state along the condition-specific probability path. 
The predicted velocity therefore varies with the evaluation state, even under a fixed condition~\citep{lipman2023flow,liu2023flow}. In existing methods, the source and target branches differ in both the condition and the evaluation state. 
As a result, their velocity difference reflects not only the change in condition but also a denoising response to the difference in evaluation state. This state-induced component can introduce responses in regions that should remain unchanged, such as pose and background, potentially contributing to unintended edits. 
The accumulated response maps in Figure~\ref{fig2} show discrepant responses between the two branches in these regions, consistent with this interpretation.

Motivated by this observation, we define the editing direction as the difference between the velocities predicted under the source and target conditions at a shared noisy observation of the current edit. This comparison holds the evaluation state fixed, isolating the effect of the condition change. 
We show that, under population-optimal velocities, this direction is proportional to the target-to-source log-density-ratio gradient, locally increasing target-relative preference~\citep{dhariwal2021diffusion,ho2022classifier}. 
Rather than deriving the edit field from a relation between the source and target trajectories, we defined it directly from the current edit. Empirically, the resulting changes are more localized to the intended region and cause fewer unintended changes.

\begin{figure}[t]
    \centering
    \begin{minipage}[c]{0.62\linewidth}
        \caption{
            \textbf{Accumulation of target-relative editing progress.}
            Progress is measured by the CLIP margin between the target and source prompts,
            normalized by the final value of each curve. Under standard integration, both
            FlowEdit and the GA field concentrate progress in later, low-noise steps,
            whereas GRAPE, which applies progress-adaptive integration to the GA field,
            distributes it more evenly without additional model evaluations.
            }
        \label{fig3}
    \end{minipage}
    \hfill
    \begin{minipage}[c]{0.35\linewidth}
        \centering
        \includegraphics[width=\linewidth]{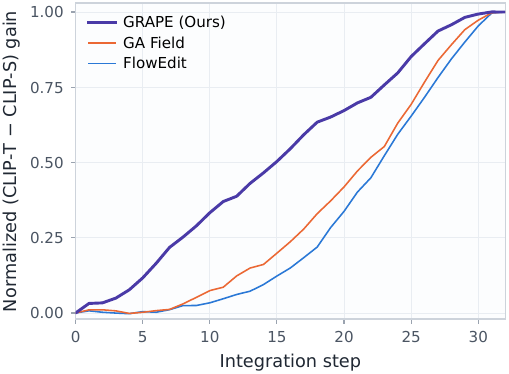}
    \end{minipage}
\end{figure}

We next examine how to integrate the editing direction over the noise schedule. 
Since clean-space updates use velocities evaluated at noisy observations, editing progress can lag behind the noise schedule. We find that standard integration concentrates much of this progress in late, low-noise stages (Figure~\ref{fig3}), leaving the edit behind the schedule for much of the process.
Consequently, the edit may reach late noise levels before sufficient target-relative change has been realized.
To reduce this gap, we propose progress-adaptive integration, which increases the update along the same editing direction only when the edit falls behind a progress reference aligned with the noise schedule. Together, these components form GRAPE 
a training-free and inversion-free framework that revisits both how the editing direction is constructed and how it is applied.

Across SD3~\citep{esser2024scaling}, FLUX.1-dev~\citep{flux2024}, and Qwen-Image~\citep{wu2025qwenimage} on PIE-Bench~\citep{ju2024pnp}, GRAPE consistently improves the trade-off between target alignment and source preservation. Our component analyses support the improved localization of the gradient-aligned field and the complementary effect of progress-adaptive integration, while reduced-step experiments show that these gains persist under substantially lower computation.

\section{Preliminaries: Inversion-Free Flow Editing}
\label{sec:preliminaries}

We consider a pretrained text-conditioned rectified flow
model~\citep{liu2023flow,lipman2023flow,albergo2023building} with velocity $v_\theta(x,\sigma;c)$,
where $c$ is a text condition and $\sigma\in[0,1]$ denotes flow time from clean
data ($\sigma=0$) to Gaussian noise ($\sigma=1$). The model follows the linear
probability path $x_\sigma=(1-\sigma)x_0+\sigma\epsilon$ with
$x_0\sim p_0(\cdot\mid c)$ and $\epsilon\sim\mathcal{N}(0,I)$, and is trained to
predict its velocity $\epsilon-x_0$. The corresponding clean prediction is
$\widehat{x}_0(x,\sigma;c)=x-\sigma v_\theta(x,\sigma;c)$. We abbreviate the
source- and target-conditional velocities as
$v_{\mathrm{src}}(x,\sigma)=v_\theta(x,\sigma;c_{\mathrm{src}})$ and
$v_{\mathrm{tgt}}(x,\sigma)=v_\theta(x,\sigma;c_{\mathrm{tgt}})$, which in
practice include classifier-free guidance~\citep{ho2022classifier}.

FlowEdit~\citep{kulikov2025flowedit} derives a direct editing trajectory from an inversion-based formulation. Let $x_\sigma^{\mathrm{src}}$ denote the source trajectory obtained by inverting $x_{\mathrm{src}}$ along the source-conditional flow, and let $x_\sigma^{\mathrm{tgt}}$ denote the target trajectory generated from the same Gaussian endpoint along the target-conditional flow. The corresponding editing trajectory is
\begin{equation}
    z_\sigma^{\mathrm{inv}}
    =
    x_{\mathrm{src}}
    +x_\sigma^{\mathrm{tgt}}
    -x_\sigma^{\mathrm{src}}.
    \label{eq:direct_editing_trajectory}
\end{equation}
Since the two trajectories share their noise endpoint, $z_1^{\mathrm{inv}}=x_{\mathrm{src}}$, while $z_0^{\mathrm{inv}}=x_0^{\mathrm{tgt}}$ is the edited image. The flow time
$\sigma$ thus indexes both the noise level of the two generative trajectories and the progress of the edit from the source to the target.

FlowEdit avoids inversion by replacing the source trajectory with a stochastic source-side state. At step $i$, it samples $\epsilon_i\sim\mathcal{N}(0,I)$ and constructs $q_i=(1-\sigma_i)x_{\mathrm{src}}+\sigma_i\epsilon_i$. The displacement accumulated in the clean editing state $z_i$ is then transferred to
the target side as $p_i=q_i+z_i-x_{\mathrm{src}}$. Writing $q_\sigma$ and
$p_\sigma$ for these states in continuous time, the sampled reverse-time field and the resulting dynamics are
\begin{equation}
    u_\sigma^{\mathrm{FE}}
    =
    v_{\mathrm{src}}(q_\sigma,\sigma)
    -
    v_{\mathrm{tgt}}(p_\sigma,\sigma),
    \qquad
    \frac{d z_\sigma}{d\sigma}
    =
    -\mathbb{E}_{\epsilon}\left[u_\sigma^{\mathrm{FE}}\right]
    =
    \mathbb{E}_{\epsilon}\left[
        v_{\mathrm{tgt}}(p_\sigma,\sigma)
        -
        v_{\mathrm{src}}(q_\sigma,\sigma)
    \right].
    \label{eq:flowedit_dynamics}
\end{equation}
The dynamics are initialized at $z_{\sigma_{\max}}=x_{\mathrm{src}}$, where $\sigma_{\max}<1$ sets the noise level at which editing begins, and integrated toward $\sigma=0$, with the expectation approximated using sampled noise. The source and target velocities are evaluated at two different noisy states, which differ by the accumulated edit $z_\sigma-x_{\mathrm{src}}$. We refer to editing fields constructed in this way as trajectory-derived, since they are derived from the trajectory relation in \eqref{eq:direct_editing_trajectory}.

\begin{figure}
    \centering
    \includegraphics[width=\linewidth]{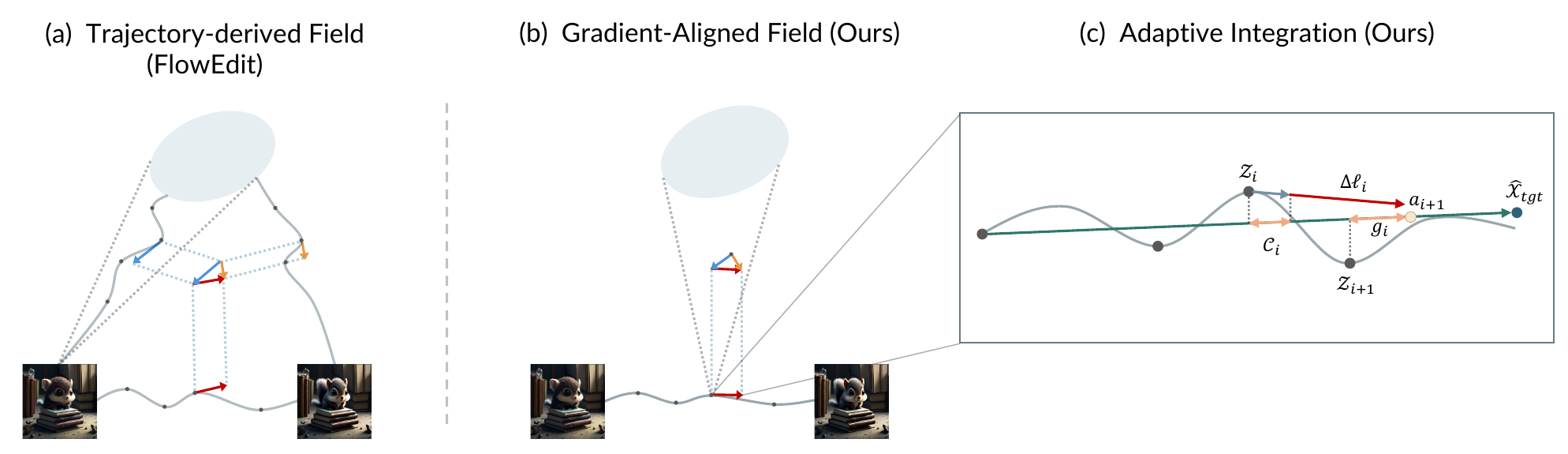}
    \caption{
        \textbf{Overview of GRAPE.}
        At each step, GRAPE forms a shared noisy observation of the current edit and
        evaluates both conditions to obtain the gradient-aligned (GA) field.
        Progress-adaptive integration compares the nominal update with a
        noise-schedule-aligned reference and lengthens the step only when the edit
        falls behind, without changing the GA direction.
        }
    \label{fig4}
\end{figure}

\section{Rethinking Inversion-Free Dynamics}

Our analysis focuses on two aspects of these dynamics, velocity-field construction and integration. The former leads to a gradient-aligned field derived from target-relative preference (Section~\ref{sec:velocity_field}), while the latter motivates progress-adaptive integration based on editing progress in the clean state (Section~\ref{sec:integration}). Figure~\ref{fig4} provides an overview of GRAPE.

\subsection{Velocity Field}
\label{sec:velocity_field}

Since inversion-free editing directly updates a clean editing state, we define the editing direction by how it increases the target-relative preference of the current state. Rather than deriving the field from a relation between source and target trajectories, we compare both conditions at a shared noisy observation of the current edit.

\subsubsection{Gradient-Aligned Field}
\label{sec:ga_field}

In trajectory-derived fields, the source and target velocities are evaluated at $q_i$ and $p_i$, which differ by the accumulated edit $z_i-x_{\mathrm{src}}$ (Section~\ref{sec:preliminaries}). Since a conditional velocity depends on its evaluation state even under a fixed condition, and both the condition and the state change from $q_i$ to $p_i$, their difference cannot separate the response to the condition change from that to the state difference. We make this decomposition explicit in Section~\ref{sec:field_comparison}.

Isolating the effect of the condition change therefore requires evaluating both conditions at the same state. A natural choice for this state is a noisy
observation of the current edit, since it is the quantity being updated and
reflects the edit accumulated so far. We retain the noise schedule and the
linear probability path of the preceding dynamics, and at noise level
$\sigma_i$ define the reverse-time editing direction as
\begin{equation}
    s_i=(1-\sigma_i)z_i+\sigma_i\epsilon_i,\quad
    \epsilon_i\sim\mathcal{N}(0,I),\qquad
    u_i^{\mathrm{GA}}
    =v_{\mathrm{src}}(s_i,\sigma_i)-v_{\mathrm{tgt}}(s_i,\sigma_i).
    \label{eq:ga_field}
\end{equation}
Since $s_i$ is constructed from the current $z_i$ at every step, both conditional velocities are evaluated at the same observation of the evolving edit. We refer to $u_i^{\mathrm{GA}}$ as the gradient-aligned (GA) field, whose gradient interpretation is established in Proposition~\ref{prop:ga}.

\paragraph{Target-relative preference.}
We define the target-relative preference of the current edit
as the target-to-source log-density ratio at the shared observation $s_i$,

\begin{equation}
    F_i(z_i;\epsilon_i)
    =
    \log
    \frac{
    p_{\sigma_i}(s_i\mid c_{\mathrm{tgt}})
    }{
    p_{\sigma_i}(s_i\mid c_{\mathrm{src}})
    },
    \label{eq:density_ratio_objective}
\end{equation}

where $p_{\sigma_i}(\cdot\mid c)$ denotes the conditional marginal density at
noise level $\sigma_i$. Since $s_i$ is a noisy observation of $z_i$, $F_i$
quantifies the target-relative preference of the current edit at noise level
$\sigma_i$, and approaches the preference of $z_i$ itself as $\sigma_i$
decreases. For fixed $\epsilon_i$ and $\sigma_i$, $\nabla_{z_i}F_i$ gives the
direction of steepest local increase in this preference.

\vspace{6pt}
\begin{proposition}
\label{prop:ga}
For each condition $c$, let
$v_c^*(x,\sigma)=\mathbb{E}\left[\epsilon-x_0\mid x_\sigma=x,\,c\right]$
denote the population-optimal velocity of the Gaussian linear probability path,
and write $v_{\mathrm{src}}^*=v_{c_{\mathrm{src}}}^*$ and
$v_{\mathrm{tgt}}^*=v_{c_{\mathrm{tgt}}}^*$. Then, for $0<\sigma_i<1$ and fixed
$\epsilon_i$,
\begin{equation}
    \nabla_{z_i}F_i
    =
    \frac{(1-\sigma_i)^2}{\sigma_i}
    \left[
        v_{\mathrm{src}}^{*}(s_i,\sigma_i)
        -
        v_{\mathrm{tgt}}^{*}(s_i,\sigma_i)
    \right].
    \label{eq:ga_gradient}
\end{equation}
\end{proposition}
Evaluating both velocities at the same observation cancels their
condition-independent terms, leaving the difference of the conditional
scores~\citep{song2021score}. The proof is given in Appendix~\ref{app:proof}. Since the coefficient in \eqref{eq:ga_gradient} is positive, the population-optimal GA field is aligned with $\nabla_{z_i}F_i$. As the
pretrained velocities approximate their population-optimal counterparts,
$u_i^{\mathrm{GA}}$ approximates this direction in practice.

With classifier-free guidance, the population-optimal GA field remains
aligned with the gradient of a modified potential. Equal source and
target guidance weights scale $F_i$, whereas unequal weights introduce
a log-density-ratio term between the target and unconditional
distributions. We derive this extension in Appendix~\ref{app:proof}.

\paragraph{Continuous-time dynamics.}
The corresponding mean-field continuous-time dynamics are
\begin{equation}
    \frac{d z_\sigma}{d\sigma}
    =
    -\mathbb{E}_{\epsilon}\left[u_\sigma^{\mathrm{GA}}\right]
    =
    \mathbb{E}_{\epsilon}\left[
        v_{\mathrm{tgt}}(s_\sigma^\epsilon,\sigma)
        -
        v_{\mathrm{src}}(s_\sigma^\epsilon,\sigma)
    \right],
    \qquad
    s_\sigma^\epsilon
    =
    (1-\sigma)z_\sigma+\sigma\epsilon.
    \label{eq:ga_dynamics}
\end{equation}

These dynamics share the form of \eqref{eq:flowedit_dynamics}, including its
initialization and integration, and differ only in the evaluation states of the two velocities. Here, $z_\sigma$ denotes the clean editing state indexed by the noise schedule rather than a noisy state along the generative flow trajectory, a distinction we return to in Section~\ref{sec:integration}. Evaluating both conditions at the same observation also lets their
classifier-free guidance reuse a single unconditional prediction, saving one model evaluation per step on backbones with explicit guidance.

\subsubsection{Comparison with Trajectory-Derived Fields}
\label{sec:field_comparison}

The density-ratio perspective also applies to the trajectory-derived field of Section~\ref{sec:preliminaries}. Let $u_i^{\mathrm{FE},*}$ denote the FlowEdit field under the population-optimal velocities. Adding and subtracting the source-conditional velocity at the target-side state $p_i$ gives

\begin{equation}
    u_i^{\mathrm{FE},*}
    =
    \underbrace{
    \frac{\sigma_i}{1-\sigma_i}
    \nabla_{p_i}
    \log
    \frac{
    p_{\sigma_i}(p_i\mid c_{\mathrm{tgt}})
    }{
    p_{\sigma_i}(p_i\mid c_{\mathrm{src}})
    }
    }_{\text{target-relative steering at }p_i}
    +
    \underbrace{
    v_{\mathrm{src}}^{*}(q_i,\sigma_i)
    -
    v_{\mathrm{src}}^{*}(p_i,\sigma_i)
    }_{\text{source-field correction}}.
    \label{eq:flowedit_decomposition}
\end{equation}

This decomposition mirrors the steering and fidelity terms in
FlowSlider~\citep{endo2026flowslider}. The first term provides target-relative steering at $p_i$ through the target-to-source log-density-ratio gradient. The second term compares the same source condition at $q_i$ and $p_i$, capturing a response induced by the difference between the evaluation states. The trajectory-derived field can therefore be decomposed into target-relative
steering and a cross-state source-field correction.

The GA field consists of the steering term alone, evaluated at $s_i$, a noisy
observation of the current edit itself. The trajectory-derived steering term is instead evaluated at $p_i=s_i+\sigma_i(z_i-x_{\mathrm{src}})$, which departs from this observation in proportion to the accumulated edit, and is accompanied by a source-field correction not implied by the target-relative objective. We examine the effect of this difference on spatial localization in
Section~\ref{sec:ablation}.

\subsection{Integration}
\label{sec:integration}

We next examine how the GA field should be integrated over the editing process. In particular, we ask whether target-relative progress in the clean editing state remains synchronized with the progression of the noise schedule. This analysis motivates our progress-adaptive integration.

\subsubsection{Noise-Schedule Progress and Clean-State Response}

In inversion-based editing, the noisy latent evolves directly along the noise schedule, coupling the evaluation state to flow time along a single trajectory. Inversion-free dynamics instead evaluate the velocity at a noisy observation and apply it to update a separate clean editing state. 
Consequently, progress through the noise schedule need not translate into comparable target-relative progress in the clean state. 
Insufficient early updates can leave the clean state behind the stage represented by the noise schedule.

We use the CLIP margin~\citep{radford2021learning}, defined as the difference between similarities to the target and source prompts, as a measure of
target-relative progress. As shown in Figure~\ref{fig3}, both FlowEdit and the GA field accumulate little margin during early and intermediate steps, with most progress occurring in the late, low-noise stages. This indicates a mismatch between noise-schedule progression and the semantic progress realized in the clean editing state. Since the schedule advances independently of this accumulated progress, the clean state may reach later noise levels before sufficient target-relative change has been realized.

\subsubsection{Clean-State Reference and Adaptive Integration}
\label{sec:adaptive_integration}

To measure the lag between the accumulated edit and the noise schedule, we define a clean-state progress reference. Under shared-noise linear source and target paths, the editing-state
relation in Section~\ref{sec:preliminaries} yields the reference
\begin{equation*}
a_{i+1}^\star=\sigma_{i+1} x_{\mathrm{src}}+(1-\sigma_{i+1})x_{\mathrm{tgt}}.
\end{equation*}
Since $x_{\mathrm{tgt}}$ is unavailable during editing, we estimate its displacement using the target-conditioned clean prediction at
the shared observation,

\begin{equation}
    \widehat{x}_{\mathrm{tgt},i}
    =
    s_i-\sigma_i v_{\mathrm{tgt}}(s_i,\sigma_i),
    \qquad
    a_{i+1}
    =
    \sigma_{i+1}x_{\mathrm{src}}+(1-\sigma_{i+1})\,\widehat{x}_{\mathrm{tgt},i}
\label{eq:progress_reference}
\end{equation}

We first form the standard update
$z_{i+1}^{\mathrm{raw}}=z_i+\ell_i u_i^{\mathrm{GA}}$, where
$\ell_i=\sigma_i-\sigma_{i+1}>0$.
Let $d_i=\widehat{x}_{\mathrm{tgt},i}-x_{\mathrm{src}}$ denote the
predicted source-to-target displacement.
Since $a_{i+1}$ is constructed from an estimated target endpoint, we
compare it with the standard update only along $d_i$.
We define the directional deficit and the directional progress per unit
application length as

\begin{equation*}
    g_i
    =
    \left\langle
    a_{i+1}-z_{i+1}^{\mathrm{raw}}, d_i
    \right\rangle,
    \qquad
    c_i
    =
    \left\langle
    u_i^{\mathrm{GA}}, d_i
    \right\rangle.
\end{equation*}

A positive $g_i$ indicates that the standard update falls behind the reference along $d_i$, while a positive $c_i$ indicates that extending the GA field can reduce this deficit. We therefore define 

\begin{equation}
    \Delta\ell_i
    =
    \begin{cases}
    g_i/c_i, & g_i>0 \text{ and } c_i>0,\\[2pt]
    0, & \text{otherwise},
    \end{cases}
    \qquad
    z_{i+1}
    =
    z_i+\left(\ell_i+\Delta\ell_i\right)u_i^{\mathrm{GA}}.
    \label{eq:adaptive_update}
\end{equation}

The ratio $g_i/c_i$ gives the additional application length required to close
the directional deficit while preserving the GA direction and the evaluation
noise schedule. In practice, we add a small constant $\varepsilon$ to the
denominator and cap the total application length at $M\ell_i$ for stability.
The reference reuses the target velocity already computed for the GA field and
therefore requires no additional velocity evaluations. The complete procedure is
summarized in Algorithm~\ref{alg:grape} in Appendix~\ref{app:algorithm}.

\section{Experimental Results}

\subsection{Experimental Setup}
\label{sec:experimental_setup}

We evaluate on the 700 images of PIE-Bench~\citep{ju2024pnp} with SD3
Medium~\citep{esser2024scaling}, FLUX.1-dev~\citep{flux2024}, and
Qwen-Image~\citep{wu2025qwenimage}, against SDEdit~\citep{meng2022sdedit},
DDIB~\citep{su2023dual}, DNAEdit~\citep{xie2025dnaedit}, the inversion-free
FlowEdit~\citep{kulikov2025flowedit} and FlowAlign~\citep{kim2026flowalign}, and
the distillation-based DRFS~\citep{beaudouin2026delta}, all from their official
implementations. Following the protocol of prior inversion-free
work~\citep{kulikov2025flowedit,kim2026flowalign}, every method shares the same sampling configuration within each backbone, taking 33 steps of a $T{=}50$ schedule on SD3 and Qwen-Image and 24 of $T{=}28$ on FLUX.1-dev, with source guidance $3.5$ on SD3 and $1.5$ otherwise. We set $M$ to $3$ except on the guidance-distilled FLUX.1-dev, where it is $6$. Target guidance is swept over the range in which each backbone remains stable, and alignment is measured by CLIP-T~\citep{radford2021learning} and preservation by Structure Distance~\citep{tumanyan2022splicing}, PSNR, LPIPS~\citep{zhang2018unreasonable}, and SSIM~\citep{wang2004image} over the unedited regions. Since weaker edits trivially improve preservation,
single-operating-point results compare methods at matched edit strength, using
for each method the configuration closest to CLIP-T $26.5$, a level within the
range covered by all compared methods.

\begin{figure}[t]
    \centering
    \includegraphics[width=\linewidth]{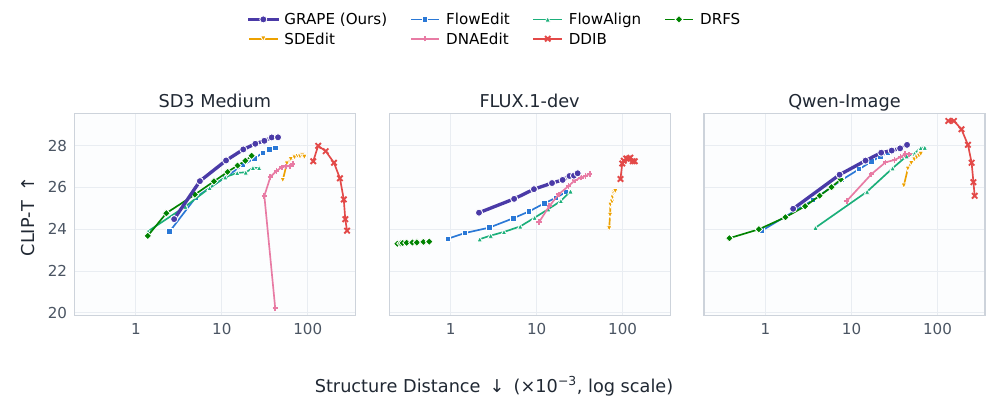}
    \caption{
        \textbf{Editability and preservation trade-offs across flow backbones.}
        Each curve traces a target-guidance sweep on PIE-Bench for SD3 Medium,
        FLUX.1-dev, and Qwen-Image from left to right. Higher CLIP-T and lower
        Structure Distance are better.
    }
    \label{fig5}
\end{figure}

\subsection{Quantitative Results}
\label{sec:quantitative_results}

\paragraph{Editability and preservation trade-off.}
Figure~\ref{fig5} compares CLIP-T and Structure Distance across the full target-guidance sweep. GRAPE forms the upper-left envelope on all three backbones, preserving the source structure better at comparable CLIP-T and achieving stronger alignment at comparable Structure Distance. Its consistent gain over FlowEdit across SD3, FLUX.1-dev and Qwen-Image indicate that the improvement is not specific to a particular architecture. Trade-off curves for LPIPS, PSNR, and SSIM are provided in the Appendix~\ref{app:quantitative}.

\paragraph{Higher-resolution evaluation.}
We also evaluate on the $1024\times1024$ real-image benchmark released by
FlowEdit, containing 77 images and 280 prompt pairs. We retain each
method's PIE-Bench settings and vary target guidance as in the main
evaluation, without resolution-specific tuning. Since edit masks are
unavailable, preservation is measured over the full image.
Figure~\ref{fig:high_res} shows that GRAPE has lower Structure Distance
at comparable CLIP-T across the overlapping range. 

\paragraph{Perceptual and human-aligned evaluation.}
We report DreamSim~\citep{fu2023dreamsim} and
EditHF~\citep{xu2026edithf} to assess perceptual similarity and
human-aligned edit quality. At matched CLIP-T on SD3, GRAPE has the
lowest DreamSim and the highest EditHF preservation and visual-quality
scores, with competitive alignment (Table~\ref{tab:human_metrics}).
Results for FLUX.1-dev and Qwen-Image are in
Appendix~\ref{app:quantitative}.

\paragraph{Human preference study.}
Twenty-one non-author participants each judged 20 blind pairs of
PIE-Bench edits. We selected cases without method labels, requiring
every compared method to have a VLM instruction-following score of at
least 4. Participants chose the result that better follows the
instruction while preserving unrelated content, or ``Not sure.''
GRAPE was preferred in 57--76\% of responses across the four baselines
(Figure~\ref{fig:human_study}).

\begin{figure}[t]
    \centering
    \includegraphics[width=1.0\linewidth]{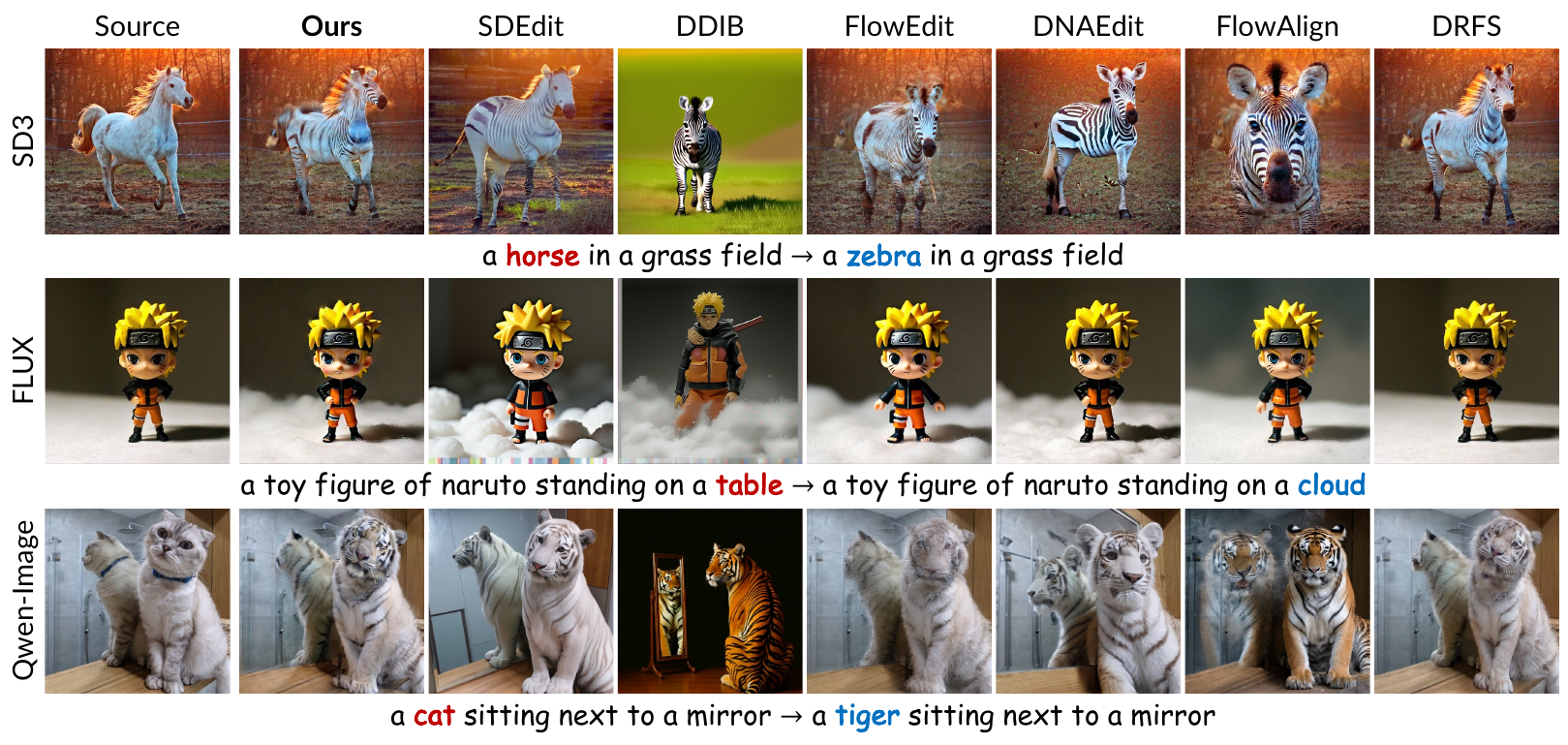}
        \caption{
        \textbf{Qualitative comparison on SD3, FLUX.1-dev, and Qwen-Image.}
        Methods are compared at matched CLIP-T. In each prompt, removed words are
        shown in red and added words in blue. Competing methods often alter the
        orientation, composition, or identity of the source content, whereas GRAPE better preserves unedited content. Remaining baselines are shown in
        Appendix~\ref{app:qualitative}.
    }
    \vspace{-4mm}
    \label{fig6}
\end{figure}

\begin{table}
    \setlength{\belowcaptionskip}{10pt}
    \caption{
        \textbf{Perceptual and human-aligned evaluation on SD3 at matched edit
        strength.} EHF-A, EHF-P, and EHF-V denote EditHF alignment, preservation, and quality scores~\citep{xu2026edithf}.
    }
    \label{tab:human_metrics}
    \centering
    \setlength{\tabcolsep}{6.5pt}
    \renewcommand{\arraystretch}{0.95}
    \begin{tabular}{lcccccc}
        \toprule
        Method & CLIP-T & Structure $\downarrow$ & DreamSim $\downarrow$
        & EHF-A $\uparrow$ & EHF-P $\uparrow$ & EHF-V $\uparrow$ \\
        \midrule
        SDEdit       & 26.35 & 51.12 & 0.2882          & 50.53          & 39.71          & 40.64 \\
        DDIB         & 26.43 & 236.58 & 0.5723          & 46.18          & 34.78          & 32.35 \\
        FlowEdit     & 26.48 & 10.99 & 0.1358          & \textbf{53.44} & 51.75          & 50.55 \\
        DNAEdit      & 26.50 &  36.74 & 0.2769          & 51.17          & 41.62          & 41.77 \\
        FlowAlign    & 26.49 & 10.97 & 0.1619          & 53.29          & 51.54          & 49.87 \\
        DRFS         & 26.29 & 8.09 & 0.1082          & 52.87          & 53.10          & 51.18 \\
        \midrule
        GRAPE (Ours) & 26.56 & \textbf{6.54} & \textbf{0.1034} & 52.95          & \textbf{54.00} & \textbf{51.44} \\
        \bottomrule
    \end{tabular}
\end{table}

\noindent\begin{minipage}{\linewidth}
\centering
\begin{minipage}[t]{0.53\linewidth}
    \vspace{0pt}
    \centering
    \parbox[c][4.2cm][c]{\linewidth}{\centering
        \includegraphics[width=\linewidth,height=4.2cm,keepaspectratio]
        {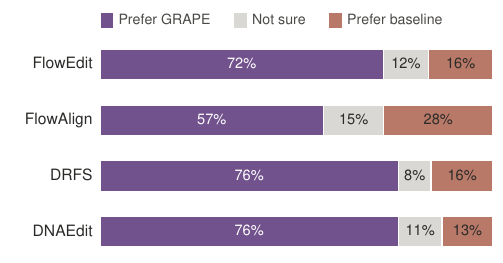}}
    \captionof{figure}{\textbf{Human preference study.}
    Percentages include ``Not sure'' responses.}
    \label{fig:human_study}
\end{minipage}\hfill
\begin{minipage}[t]{0.44\linewidth}
    \vspace{0pt}
    \centering
    \parbox[c][4.2cm][c]{\linewidth}{\centering
        \includegraphics[width=\linewidth,height=4.2cm,keepaspectratio]
        {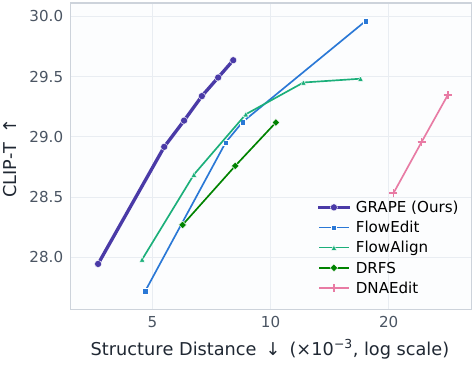}}
    \captionof{figure}{\textbf{$1024\times1024$ trade-offs.}
    Full-image Structure Distance versus CLIP-T.}
    \label{fig:high_res}
\end{minipage}
\end{minipage}

\subsection{Qualitative Results}
\label{sec:qualitative_results}

Figure~\ref{fig6} compares editing results across representative
categories and backbones at matched edit strength. While all methods apply the
requested change, competing methods often alter content beyond it, whereas
GRAPE better preserves source-specific content such as orientation, geometry,
and background structure. These examples visually support the trade-offs
observed in Figure~\ref{fig5}.

\subsection{Ablation and Analysis}
\label{sec:ablation}

\paragraph{Component contributions.}
Figure~\ref{fig:ablation} shows the overall trade-off across FlowEdit,
the GA field, and GRAPE. The GA field reduces Structure Distance at
comparable CLIP-T. Adding PAI advances the edit further at the same
target guidance while retaining better preservation over most of the
overlapping CLIP-T range.

\begin{figure}[t]
    \centering
    \includegraphics[width=\linewidth]{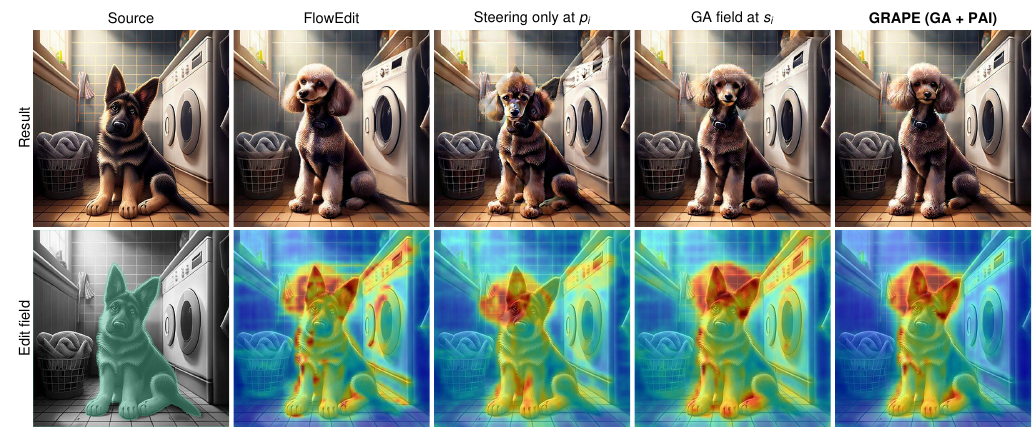}
    \caption{\textbf{Stepwise component ablation on SD3.}
    From left to right, we remove FlowEdit's source-field correction,
    evaluate steering at the shared observation $s_i$, and add
    progress-adaptive integration. The top row shows edited results.
    The bottom row shows the source edit mask and accumulated field
    response magnitudes.}
    \label{fig:component_qual}
\end{figure}

To separate the contributions of the individual operations, we compare
FlowEdit, steering at $p_i$ without the source-field correction, the GA
field at $s_i$, and GRAPE on SD3. At comparable CLIP-T, Structure
Distance ($\times 10^{-3}$) decreases successively from 10.99 to 8.52,
7.97, and 6.54. Figure~\ref{fig:component_qual} shows the corresponding
edits and accumulated field responses. The result without the
source-field correction still shows overlapping source and edited
features. As analyzed in Section~\ref{sec:field_comparison}, this
intermediate field evaluates steering at $p_i$, which differs from the
shared observation $s_i$ by $\sigma_i(z_i-x_{\mathrm{src}})$. The overlap
is less apparent when steering is evaluated at $s_i$, consistent with
the localization results reported below. PAI then changes the
application length of the GA field without redefining its direction.

\paragraph{Editing-field localization.}
We next examine whether the GA field concentrates the editing response within
the intended region. We compare FlowEdit and the GA field at matched edit
strength, using the same noise schedule and noise samples with adaptive
integration disabled. We accumulate the magnitude of each editing field over
all steps and evaluate it against the PIE-Bench masks. As reported in
Table~\ref{tab:localization}, the GA field concentrates its response more
closely within the editing region, improving all four localization metrics.

\begin{table}[t]
    \centering
    \caption{
        \textbf{Performance under reduced inference budgets on SD3.}
        Each cell reports FlowEdit / GRAPE. $T$ denotes the schedule discretization,
        $N_{\mathrm{edit}}$ the number of editing updates, and NFE the number of
        velocity network evaluations. GRAPE outperforms FlowEdit at every budget.
    }
    \label{tab:nfe}
    \renewcommand{\arraystretch}{0.95}
    \begin{tabular*}{\linewidth}{@{\extracolsep{\fill}}cccccc@{}}
        \toprule
        $T/N_{\mathrm{edit}}$ & NFE & CLIP-T $\uparrow$ & Structure $\downarrow$
        & PSNR $\uparrow$ & LPIPS $\downarrow$ \\
        \midrule
        50/33 & 132 / \textbf{99} & 26.48 / \textbf{26.56} & 10.99 / \textbf{6.47}
              & 26.99 / \textbf{29.78} & 45.1 / \textbf{29.7} \\
        20/13 & 52 / \textbf{39}  & 26.37 / \textbf{26.58} & 11.19 / \textbf{8.28}
              & 26.59 / \textbf{28.63} & 47.1 / \textbf{37.6} \\
        15/10 & 40 / \textbf{30}  & 26.46 / \textbf{26.76} & 13.31 / \textbf{9.77}
              & 25.71 / \textbf{27.88} & 54.0 / \textbf{43.5} \\
        \bottomrule
    \end{tabular*}
\end{table}

\begin{figure}
    \centering
    \sbox0{\includegraphics[width=0.48\linewidth]{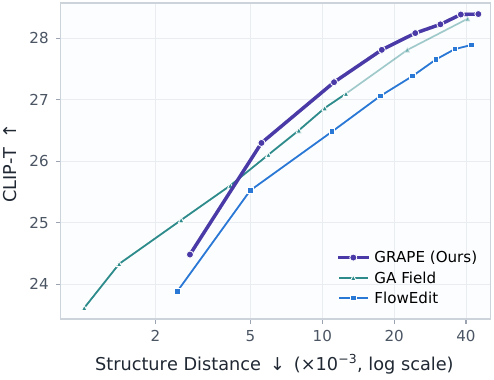}}%
    \begin{minipage}[t]{0.50\linewidth}
        \vspace{0pt}
        \centering
        \usebox0
        \captionof{figure}{
            \textbf{Component analysis on SD3.} CFG values beyond the range used in the main experiments are shown with reduced opacity.
        }
        \label{fig:ablation}
    \end{minipage}
    \hfill
    \begin{minipage}[t][\ht0][c]{0.47\linewidth}
    \centering
    \vspace{1cm}
    \captionof{table}{
        \textbf{Editing-field localization.}
        Accumulated field responses evaluated against the spatial masks of 161
        PIE-Bench examples, at matched edit strength with adaptive integration
        disabled. Higher values indicate that more of the response falls inside the editing region, and the GA field improves all four metrics.
    }
    \label{tab:localization}
    \renewcommand{\arraystretch}{1.0}
    \setlength{\tabcolsep}{12pt}      
    \begin{tabular}{lcc}
        \toprule
        Metric & FlowEdit & GA field \\ 
        \midrule
        CLIP-T & 26.48 & 26.50 \\
        \midrule
        AUROC $\uparrow$   & 0.666 & \textbf{0.803} \\
        IoU $\uparrow$     & 0.245 & \textbf{0.404} \\
        Lift $\uparrow$    & 1.164 & \textbf{1.365} \\
        Mass-in $\uparrow$ & 0.274 & \textbf{0.293} \\
        \bottomrule
    \end{tabular}
\end{minipage}
\end{figure}

\paragraph{Reduced inference budgets.}
Table~\ref{tab:nfe} compares both methods under reduced budgets. Reducing the
number of steps does not improve FlowEdit, and GRAPE outperforms it on all
metrics at every budget. With 10 editing updates and 30 velocity evaluations,
GRAPE also surpasses FlowEdit at its full budget of 33 updates and 132
evaluations, using less than a quarter of the computation.

On an RTX A6000 with batch size one, GRAPE reduces end-to-end editing
time from 4.50 to 3.41 seconds per image at 33 updates, with nearly
identical peak memory. At 10 updates, the time decreases from 1.50
to 1.18 seconds per image.

\section{Conclusion}
\label{sec:conclusion}

We revisited inversion-free flow editing through the construction and
integration of its editing dynamics. Trajectory-derived fields compare the
source and target conditions at different noisy states, which lets their
velocity difference reflect a denoising response to the state difference in
addition to the condition change. GRAPE instead evaluates both conditions at a
shared observation of the current edit, yielding a field aligned with the
gradient of target-relative preference under an ideal model, and applies it with
progress-adaptive integration that lengthens the step when the edit falls
behind the noise schedule. Across three flow backbones, GRAPE consistently
improves the trade-off between target alignment and source preservation without
training or inversion. We hope this perspective provides a useful basis for
analyzing and designing inversion-free editing dynamics.

\paragraph{Limitations.}
Our theoretical characterization holds for the population-optimal velocity,
which the pretrained model only approximates. The progress reference relies on a
single-step target prediction that can be inaccurate at high noise levels.
Extending the dynamics to video editing, where temporal consistency must also be
maintained, is left for future work.

\section*{AI Use Statement}

In this work, we used generative AI tools to assist with refining conceptual
frameworks and mathematical formulations, receiving feedback on research
methodology and experimental design, implementing and debugging code,
interpreting preliminary experimental results, and translating and editing
the manuscript. We additionally used generative AI tools for literature
search and summarization, paper organization, title suggestions, and
readability improvements.

All AI-assisted mathematical arguments and research claims were independently
examined by the authors. AI-assisted code was manually reviewed and tested,
and all reported experimental results were produced and verified using our
evaluation pipeline. The authors take full responsibility for the final
content of this work, including all text, claims, code, and artifacts produced
with the assistance of generative AI.

\section*{Reproducibility Statement}

We describe the method and provide pseudocode in Appendix~\ref{app:algorithm}, with implementation details, hyperparameters, evaluation protocols, and additional ablations in
Appendix~\ref{app:details}. We report the pretrained models, dataset, sampling
configurations, guidance scales, and metric implementations used
in our experiments. Code is available at \url{https://github.com/useok-choi/GRAPE}.

\section*{Ethics Statement}

This work studies training-free image editing using publicly available
pretrained generative models and an established evaluation benchmark. Our
human preference study involved 21 volunteer participants who compared pairs
of edited images. Participation was voluntary, and no personally identifiable
information was collected. As with other image editing techniques, the proposed
method may inherit biases from the underlying models and could potentially be
misused to create misleading visual content. We encourage responsible use in
accordance with the licenses and usage policies of the corresponding models and
datasets.

\section*{Acknowledgments}

This work was supported in part by the IITP \mbox{RS-2024-00457882} (AI Research Hub Project), IITP \mbox{RS-2020-II201361}, NRF \mbox{RS-2024-00345806}, NRF \mbox{RS-2023-00262002}, and IITP \mbox{RS-2026-25616313}.

\bibliography{iclr2027_conference}
\bibliographystyle{iclr2027_conference}

\appendix
\newpage
\begin{center}
    {\LARGE\bfseries Appendix}
\end{center}
\vspace{2em}

\noindent{\large\bfseries Table of Contents}
\vspace{0.8em}

\noindent
\hyperref[app:related]{\textbf{Appendix A}\enspace Related Work}
\dotfill \pageref{app:related}\\[1.5em]
\hyperref[app:proof]{\textbf{Appendix B}\enspace Theoretical Analysis}
\dotfill \pageref{app:proof}\\[1.5em]
\hyperref[app:algorithm]{\textbf{Appendix C}\enspace Algorithm}
\dotfill \pageref{app:algorithm}\\[1.5em]
\hyperref[app:details]{\textbf{Appendix D}\enspace Experimental Details}
\dotfill \pageref{app:details}\\[1.5em]
\hyperref[app:quantitative]{\textbf{Appendix E}\enspace Additional Quantitative Results}
\dotfill \pageref{app:quantitative}\\[1.5em]
\hyperref[app:qualitative]{\textbf{Appendix F}\enspace Additional Qualitative Results}
\dotfill \pageref{app:qualitative}\\[1.5em]
\vspace{3em}

\section{Related Work}
\label{app:related}

\paragraph{Inversion-based editing.}
Editing a real image with a pretrained model typically begins by recovering a
noise sample that reproduces it. DDIM inversion~\citep{song2021denoising} gives
the basic procedure, and subsequent work reduces the reconstruction error it
incurs under guidance~\citep{mokady2023null,wallace2023edict,ju2024pnp} or
controls generation through attention and feature
injection~\citep{hertz2023prompt,tumanyan2023plug,cao2023masactrl,avrahami2025stable}.
The same difficulty reappears for rectified flow models, where inversion is
formulated as optimal control~\citep{rout2025semantic}, solved with
higher-order solvers~\citep{wang2025taming}, or avoided by aligning the noise in
the forward direction~\citep{xie2025dnaedit}.
FireFlow~\citep{deng2025fireflow} uses a specialized solver for rectified-flow
inversion, while UniEdit-Flow~\citep{jiao2026unieditflow} combines inversion
and editing in a predictor-corrector framework. These approaches require a
separate inversion pass, whose cost and residual error motivate the
inversion-free setting we study.

\paragraph{Inversion-free editing.}
Inversion-free methods keep the edited image in clean image space and update it
with a direction obtained from conditional predictions.
FlowEdit~\citep{kulikov2025flowedit} constructs such a direction for flow models
by replacing the source and target trajectories with states built from the
source image and the accumulated edit. Subsequent work adds corrections on top
of this construction, including trajectory
regularization~\citep{kim2026flowalign}, continuous control of editing
strength~\citep{endo2026flowslider}, and an extension to video
editing~\citep{li2026flowdirector}. These methods differ in the corrections they
apply, but all of them evaluate the source and target conditions at distinct
states, which is the property we revisit in Section~\ref{sec:velocity_field}.

\paragraph{Score distillation for editing.}
A separate line formulates editing as an optimization problem in which the
edited image is updated with gradients derived from a pretrained model, using
the difference between target- and source-conditioned predictions to suppress
the bias that would otherwise degrade the source content.
DRFS~\citep{beaudouin2026delta} adapts this formulation to rectified flow
models with a two-branch objective. These methods optimize the image with
repeated gradient steps outside any sampling trajectory, whereas we define a
field that is integrated once along the noise schedule, and their two branches
are anchored differently rather than evaluated at a single observation of the
current edit.

\paragraph{Optimization-based approaches.}
FlowOpt~\citep{ronai2025flowopt} treats the entire flow process as a black box
and optimizes it without backpropagation for either inversion or direct editing.
FlowCycle~\citep{wang2025flowcycle} optimizes learnable corruption noise under
cycle-consistency constraints to construct a target-aware intermediate state.
SONIC~\citep{baek2025sonic} optimizes the initial noise for training-free
inpainting.

\paragraph{Guidance and sampling schedules.}
Classifier and classifier-free
guidance~\citep{dhariwal2021diffusion,ho2022classifier} steer generation with a
term proportional to the gradient of an implicit classifier, the interpretation
we use in Proposition~\ref{prop:ga}. A related line studies how sampling steps
are distributed along the schedule, either by adapting the step size to the
local integration error~\citep{jolicoeur2021gotta,lu2022dpm} or by designing the
schedule in advance~\citep{karras2022elucidating}. Our criterion is different,
comparing the edit accumulated in the clean state against the progress the
schedule assumes. The uneven accumulation we observe is consistent with the
coarse-to-fine behavior reported for diffusion
models~\citep{choi2022perception,rissanen2023generative}.

\section{Theoretical Analysis}               
\label{app:proof}

\subsection{Gradient alignment of the shared state field}
\label{app:ga_alignment}

We prove Proposition 1 for $0<\sigma<1$ and the Gaussian linear probability path
$x_\sigma=(1-\sigma)x_0+\sigma\epsilon$, where
$\epsilon\sim\mathcal{N}(0,I)$ is independent of $x_0$ and the condition $c$. Let
$m_c(x,\sigma)=\mathbb{E}[x_0\mid x_\sigma=x,c]$ and denote the
conditional score by $h_c(x,\sigma)=\nabla_x\log p_\sigma(x\mid c)$.
Conditioned on $x_0$, the path gives
$x_\sigma\sim\mathcal{N}((1-\sigma)x_0,\sigma^2I)$. The score of this
Gaussian mixture is the posterior average of the component scores,
\begin{equation*}
    h_c(x,\sigma)
    =\mathbb{E}\left[
       -\frac{x-(1-\sigma)x_0}{\sigma^2}
       \;\middle|\;x_\sigma=x,c\right].
\end{equation*}
Taking the conditional expectation gives
\begin{equation}
    h_c(x,\sigma)
    =-\frac{x-(1-\sigma)m_c(x,\sigma)}{\sigma^2}.
    \label{eq:app_score_identity}
\end{equation}
The path velocity is $\epsilon-x_0$. Since
$\epsilon-x_0=(x_\sigma-x_0)/\sigma$, conditioning on $x_\sigma=x$ gives
\begin{equation}
    v_c^*(x,\sigma)
    =\mathbb{E}[\epsilon-x_0\mid x_\sigma=x,c]
    =\frac{x-m_c(x,\sigma)}{\sigma}.
    \label{eq:app_velocity_score}
\end{equation}
Solving \eqref{eq:app_score_identity} for the conditional mean gives
$m_c(x,\sigma)=(x+\sigma^2h_c(x,\sigma))/(1-\sigma)$. Substituting this
expression into \eqref{eq:app_velocity_score} gives
\begin{equation}
    v_c^*(x,\sigma)
    =-\frac{x+\sigma h_c(x,\sigma)}{1-\sigma}.
    \label{eq:app_velocity_score_form}
\end{equation}
At a shared evaluation state $x$, the state term $-x/(1-\sigma)$ is identical
for the source and target conditions. Subtracting the two velocities cancels
that term and gives
\begin{equation}
    v_{\mathrm{src}}^*(x,\sigma)-v_{\mathrm{tgt}}^*(x,\sigma)
    =\frac{\sigma}{1-\sigma}\nabla_x
      \log\frac{p_\sigma(x\mid c_{\mathrm{tgt}})}
                    {p_\sigma(x\mid c_{\mathrm{src}})}.
    \label{eq:app_shared_score_difference}
\end{equation}
For $s_i(z_i)=(1-\sigma_i)z_i+\sigma_i\epsilon_i$, define
\begin{equation}
    F_i(z_i;\epsilon_i)
    =\log\frac{p_{\sigma_i}(s_i(z_i)\mid c_{\mathrm{tgt}})}
                   {p_{\sigma_i}(s_i(z_i)\mid c_{\mathrm{src}})}.
    \label{eq:app_preference_definition}
\end{equation}
Holding $\epsilon_i$ and $\sigma_i$ fixed gives
$\partial s_i/\partial z_i=(1-\sigma_i)I$. Applying the chain rule and
then \eqref{eq:app_shared_score_difference} yields
\begin{equation}
    \nabla_{z_i}F_i(z_i;\epsilon_i)
    =(1-\sigma_i)\bigl[h_{\mathrm{tgt}}(s_i,\sigma_i)
                       -h_{\mathrm{src}}(s_i,\sigma_i)\bigr]
    =\frac{(1-\sigma_i)^2}{\sigma_i}u_i^{\mathrm{GA},*}.
    \label{eq:app_ga_alignment}
\end{equation}
This proves Proposition 1. In particular, when
$u_i^{\mathrm{GA},*}\neq 0$, its directional derivative is
\begin{equation}
    \left\langle\nabla_{z_i}F_i,u_i^{\mathrm{GA},*}\right\rangle
    =\frac{(1-\sigma_i)^2}{\sigma_i}
      \left\|u_i^{\mathrm{GA},*}\right\|^2>0.
    \label{eq:app_local_ascent}
\end{equation}
The result concerns a local step at a fixed noise level. It does not assert
that the preference increases along the entire editing trajectory, where
both the state and the noise level change.

\paragraph{Classifier free guidance.}
The proposition above uses the population-optimal conditional velocities.
For standard classifier free guidance, write
$\tilde v_c=v_\varnothing^*+w_c(v_c^*-v_\varnothing^*)$, where
$v_\varnothing^*$ is the ideal unconditional velocity. If the source and
target branches use weights $w_{\mathrm{src}}$ and $w_{\mathrm{tgt}}$,
respectively, expanding the guidance formula gives
\begin{equation*}
    \tilde v_{\mathrm{src}}-\tilde v_{\mathrm{tgt}}
    =w_{\mathrm{src}}v_{\mathrm{src}}^*
     -w_{\mathrm{tgt}}v_{\mathrm{tgt}}^*
     +(w_{\mathrm{tgt}}-w_{\mathrm{src}})v_\varnothing^*.
\end{equation*}
Substituting \eqref{eq:app_velocity_score_form} into these three
velocities and writing
$h_c=\nabla_s\log p_{\sigma_i}(s_i\mid c)$ gives
\begin{equation}
\begin{split}
    \tilde v_{\mathrm{src}}-\tilde v_{\mathrm{tgt}}
    =\frac{\sigma_i}{1-\sigma_i}\bigl[
       w_{\mathrm{tgt}}h_{\mathrm{tgt}}
       -w_{\mathrm{src}}h_{\mathrm{src}}
       +(w_{\mathrm{src}}-w_{\mathrm{tgt}})h_\varnothing\bigr].
\end{split}
\label{eq:app_cfg_score_difference}
\end{equation}
The state terms cancel because the coefficients of the three velocities
sum to zero. Since each score is a gradient of a log density, the bracket
is the gradient of the following potential.
\begin{equation}
\begin{split}
    \tilde F_i(z_i;\epsilon_i)
    ={}&w_{\mathrm{tgt}}\log p_{\sigma_i}(s_i\mid c_{\mathrm{tgt}})
       -w_{\mathrm{src}}\log p_{\sigma_i}(s_i\mid c_{\mathrm{src}})\\
      &+(w_{\mathrm{src}}-w_{\mathrm{tgt}})
        \log p_{\sigma_i}(s_i\mid\varnothing).
\end{split}
    \label{eq:app_cfg_potential}
\end{equation}
The same calculation gives
\begin{equation}
    \nabla_{z_i}\tilde F_i
    =\frac{(1-\sigma_i)^2}{\sigma_i}
      \left(\tilde v_{\mathrm{src}}(s_i,\sigma_i)
           -\tilde v_{\mathrm{tgt}}(s_i,\sigma_i)\right).
    \label{eq:app_cfg_alignment}
\end{equation}
The chain rule contributes the factor $1-\sigma_i$ in
\eqref{eq:app_cfg_alignment}. When both branches use the same positive
weight $w$, the unconditional terms cancel and $\tilde F_i=wF_i$. With
unequal weights, the field aligns with this generalized CFG potential rather
than the unweighted target/source log density ratio. A learned model only
approximates these ideal velocities.

\subsection{The state dependent term in trajectory based fields}
\label{app:trajectory_decomposition}

The ideal FlowEdit field evaluates the source and target velocities at
$q_i$ and $p_i$, respectively. Adding and subtracting the source velocity
at $p_i$ gives
\begin{equation}
\begin{split}
    u_i^{\mathrm{FE},*}
    ={}&v_{\mathrm{src}}^*(q_i,\sigma_i)
        -v_{\mathrm{tgt}}^*(p_i,\sigma_i)\\
    ={}&\left[v_{\mathrm{src}}^*(p_i,\sigma_i)
               -v_{\mathrm{tgt}}^*(p_i,\sigma_i)\right]\\
      &+\left[v_{\mathrm{src}}^*(q_i,\sigma_i)
               -v_{\mathrm{src}}^*(p_i,\sigma_i)\right].
\end{split}
    \label{eq:app_fe_decomposition}
\end{equation}
\eqref{eq:app_shared_score_difference} identifies the first term
as proportional to a target/source density ratio gradient at $p_i$ for
ideal conditional velocities. The same interpretation holds up to a common
factor when both branches use equal CFG weights. The second term compares
the same source condition at two different states. Since
$p_i-q_i=z_i-x_{\mathrm{src}}$, it depends on the edit displacement even
when the condition is fixed. To express this state change explicitly, let
$\gamma_i(t)=p_i+t(q_i-p_i)$ for $t\in[0,1]$. If the source velocity is
differentiable, the chain rule and the fundamental theorem of calculus give
\begin{equation}
\begin{split}
    &v_{\mathrm{src}}^*(q_i,\sigma_i)
      -v_{\mathrm{src}}^*(p_i,\sigma_i)\\
    &\qquad=\int_0^1
       \frac{d}{dt}v_{\mathrm{src}}^*(\gamma_i(t),\sigma_i)\,dt\\
    &\qquad=\int_0^1
       J_xv_{\mathrm{src}}^*(\gamma_i(t),\sigma_i)
       (q_i-p_i)\,dt.
\end{split}
    \label{eq:app_source_field_integral}
\end{equation}
If this velocity is $L_i$-Lipschitz on the segment joining $p_i$ and
$q_i$, then
\begin{equation}
    \left\|v_{\mathrm{src}}^*(q_i,\sigma_i)
             -v_{\mathrm{src}}^*(p_i,\sigma_i)\right\|
    \leq L_i\|q_i-p_i\|
    = L_i\left\|z_i-x_{\mathrm{src}}\right\|.
    \label{eq:app_source_field_bound}
\end{equation}
This generic bound describes only the magnitude of the state dependent
term. The decomposition does not imply that the term helps or hurts editing
or source preservation. Their net effects are empirical questions addressed
in the main text.

\subsection{Interpreting the clean-state progress reference}
\label{app:progress_reference}

To interpret the reference used by adaptive integration, consider an oracle target endpoint $x_{\mathrm{tgt}}$ and let
$d^*=x_{\mathrm{tgt}}-x_{\mathrm{src}}$. The linear probability path motivates the clean-state reference
\begin{equation}
    a^*(\sigma)=x_{\mathrm{src}}+(1-\sigma)d^*.
    \label{eq:app_oracle_reference}
\end{equation}
At the end of step $i$, this reference is $a^*(\sigma_{i+1})$. It measures progress toward a fixed target endpoint, but is not generally a trajectory of the editing ODE, whose marginal velocity field need not produce a straight path. If editing starts at $\sigma_0<1$, the reference may also begin ahead of $z_0=x_{\mathrm{src}}$.

For $d^*\neq 0$, define the realized progress as the projection of the clean editing state onto $d^*$, and compare it with the progress indexed by the noise schedule:
\begin{equation}
    r_i=\frac{\langle z_i-x_{\mathrm{src}},d^*\rangle}{\|d^*\|^2},
    \qquad
    r_i^*=1-\sigma_i,
    \qquad
    L_i^*=r_i^*-r_i.
    \label{eq:app_oracle_lag}
\end{equation}
Under a nominal update $z_{i+1}=z_i+\ell_i u_i$, where $\ell_i=\sigma_i-\sigma_{i+1}$, the schedule advances by $\ell_i$, whereas realized progress advances by $\ell_i\langle u_i,d^*\rangle/\|d^*\|^2$. Thus,
\begin{equation}
    L_{i+1}^*-L_i^*
    =\ell_i\left(1-
       \frac{\langle u_i,d^*\rangle}{\|d^*\|^2}\right).
    \label{eq:app_lag_recurrence}
\end{equation}
At the terminal level $\sigma_n=0$, the reference reaches $x_{\mathrm{tgt}}$, giving
\begin{equation}
    L_n^*
    =\frac{\langle x_{\mathrm{tgt}}-z_n,d^*\rangle}{\|d^*\|^2}.
    \label{eq:app_terminal_lag}
\end{equation}
A positive terminal lag means that the edit has not completed the displacement along $d^*$. A positive intermediate lag alone does not imply a positive terminal lag, since later updates may recover the difference.

In practice, the target endpoint is unknown. We therefore estimate it from the target velocity at the current noisy observation $s_i$:
\begin{equation}
    \hat{x}_{\mathrm{tgt},i}
      =s_i-\sigma_i v_{\mathrm{tgt}}(s_i,\sigma_i),
    \qquad
    d_i=\hat{x}_{\mathrm{tgt},i}-x_{\mathrm{src}},
    \qquad
    a_{i+1}=x_{\mathrm{src}}+(1-\sigma_{i+1})d_i.
    \label{eq:app_next_reference}
\end{equation}
For the ideal unguided velocity, \eqref{eq:app_velocity_score} identifies this clean prediction with
$\mathbb{E}[x_0\mid x_{\sigma_i}=s_i,c_{\mathrm{tgt}}]$. With guidance or an approximate network, this equality need not hold. The resulting $a_{i+1}$ is therefore a comparison reference indexed by the next noise level, not a prediction of the editing trajectory.

\section{Algorithm}
\label{app:algorithm}

Algorithm~\ref{alg:grape} summarizes one editing run, where
$\widetilde{v}_c$ denotes the guidance-applied velocity. On backbones
with explicit classifier-free guidance, both conditions share one
unconditional prediction, requiring three model evaluations per step.

\begin{algorithm}[ht]
\caption{GRAPE: Gradient-Aligned, Progress-adaptive Editing}
\label{alg:grape}
\begin{algorithmic}[1]
\Require $x_{\mathrm{src}}$, prompts $c_{\mathrm{src}},c_{\mathrm{tgt}}$,
schedule $\sigma_0>\dots>\sigma_N=0$, cap $M\geq 1$,
constant $\varepsilon>0$
\State $z_0 \gets x_{\mathrm{src}}$
\For{$i=0$ \textbf{to} $N-1$}
  \State $\epsilon_i \sim \mathcal{N}(0,I)$,\quad
         $s_i \gets (1-\sigma_i)z_i+\sigma_i\epsilon_i$
    \Comment{shared observation}
  \State $u_i^{\mathrm{GA}} \gets
         \widetilde{v}_{\mathrm{src}}(s_i,\sigma_i)
         -\widetilde{v}_{\mathrm{tgt}}(s_i,\sigma_i)$
    \Comment{GA field}
  \State $\ell_i \gets \sigma_i-\sigma_{i+1}$,\quad
         $z_{i+1}^{\mathrm{raw}} \gets z_i+\ell_i u_i^{\mathrm{GA}}$
  \State $\widehat{x}_{\mathrm{tgt},i} \gets
         s_i-\sigma_i\widetilde{v}_{\mathrm{tgt}}(s_i,\sigma_i)$
    \Comment{target endpoint estimate}
  \State $d_i \gets \widehat{x}_{\mathrm{tgt},i}-x_{\mathrm{src}}$,\quad
         $a_{i+1} \gets x_{\mathrm{src}}+(1-\sigma_{i+1})d_i$
    \Comment{progress reference}
  \State $g_i \gets
         \langle a_{i+1}-z_{i+1}^{\mathrm{raw}},d_i\rangle$,\quad
         $c_i \gets \langle u_i^{\mathrm{GA}},d_i\rangle$
  \State $\Delta\ell_i \gets g_i/(c_i+\varepsilon)$
         \textbf{if} $g_i>0$ \textbf{and} $c_i>\varepsilon$,
         \textbf{else} $0$
  \State $z_{i+1} \gets
         z_i+\min(\ell_i+\Delta\ell_i,\,M\ell_i)\,u_i^{\mathrm{GA}}$
\EndFor
\State \Return $z_N$
\end{algorithmic}
\end{algorithm}

\section{Experimental Details}
\label{app:details}

\noindent\textbf{Implementation and benchmark.}
Our implementation builds on the public FlowAlign repository
~\citep{kim2026flowalign}, which follows the FlowEdit reference
implementation~\citep{kulikov2025flowedit}. We retain its sampler
structure, prompt-embedding handling, and PIE-Bench data loader, and
implement our editors through the same interface as the baselines. We evaluate all 700 PIE-Bench images
\citep{ju2024pnp}, covering ten editing categories. Images and edit masks
are processed at $512{\times}512$ resolution. We use all samples and
perform no per-sample tuning. Standard metrics are computed using the
unmodified PnPInversion evaluator
(\texttt{PnPInversion/evaluation/matrics\_calculator.py}), which scores
CLIP-T with CLIP ViT-L/14
(\texttt{openai/clip-vit-large-patch14})~\citep{radford2021learning} and
Structure Distance with DINO ViT-B/8 layer-11 key
self-similarity~\citep{tumanyan2022splicing}.

\noindent\textbf{Backbones and evaluation budgets.}
We evaluate SD3 Medium~\citep{esser2024scaling}, FLUX.1-dev
\citep{flux2024}, and Qwen-Image~\citep{wu2025qwenimage}. SD3 Medium and
Qwen-Image use explicit classifier-free guidance, whereas FLUX.1-dev is
guidance-distilled and receives guidance as a conditioning input. For
FLUX.1-dev, we cycle the latent-grid phase across steps and apply the same
procedure to all compared methods.

Inversion-based methods require both inversion and editing passes, while
inversion-free methods start partway through the schedule, so we match the
number of active steps along the trajectory rather than the nominal
schedule length. For SD3 Medium and Qwen-Image, FlowEdit, SDEdit,
DNAEdit, and GRAPE use steps $33$--$50$ of a $T=50$ schedule, FlowAlign
runs 33 steps from $\sigma=1$, and DDIB uses 17 inversion steps followed by
17 editing steps. For FLUX.1-dev, inversion-free methods use steps
$24$--$28$ of a $T=28$ schedule, FlowAlign runs 24 steps, and DDIB uses 12
inversion steps followed by 12 editing steps. DRFS is the one method whose
official configuration spans the full schedule ($n_{\mathrm{start}}=T$): we
hold it to the shared budget on SD3 Medium (steps $33$--$50$) and
FLUX.1-dev (steps $24$--$28$), and leave it at its full $T=50$ schedule on
Qwen-Image, where it therefore takes 50 steps against the 33 of every other
method.

Source guidance is $3.5$ for SD3 Medium and $1.5$ for FLUX.1-dev and
Qwen-Image. For every method, target guidance is swept over
$\{2.5, 5.0, 7.5, 10.0, 12.5, 15.0, 17.5, 20.0\}$ on SD3 Medium,
$\{1.5, 2.0, 2.5, 3.0, 3.5, 4.0, 4.5, 5.0\}$ on FLUX.1-dev, and
$\{2, 4, 6, 8, 10, 12, 14\}$ on Qwen-Image. Trade-off curves use the full
sweep. For single-point comparisons, we select the configuration whose
CLIP-T is closest to a fixed per-backbone anchor. The anchor is $26.5$ for
SD3 Medium and Qwen-Image, and $25.75$ for FLUX.1-dev, the highest CLIP-T
the inversion-free baselines attain on that backbone. Methods that do not
reach the anchor are reported at their closest configuration and marked.
Such points should not be interpreted as preservation wins, since a
method that makes little change can trivially preserve the source.

\paragraph{Measured inference cost.}
We measured end-to-end editing time on one RTX A6000 with batch size one.
Each value is the mean over 40 images after five warm-up images. Timing
includes text encoding, VAE encoding, sampling, and VAE decoding, but
excludes model loading. Table~\ref{tab:inference_cost} shows that on SD3,
the reduction in NFE translates to a reduction in latency. At the default
step budget, GRAPE uses 99 rather than 132 NFEs and takes 3.41 rather
than 4.50 seconds per image. At the reduced budget, it uses 30 rather
than 40 NFEs and takes 1.18 rather than 1.50 seconds.

On FLUX.1-dev, both methods use 48 NFEs at the default step budget and
have nearly identical latency (16.04 seconds for FlowEdit and 16.05
seconds for GRAPE). Peak memory is also nearly identical between methods,
at 16.97--16.98 GiB on SD3 and 32.05 GiB on FLUX.1-dev.

\begin{table}[t]
\centering
\caption{\textbf{Measured inference cost on SD3.}
Measurements use one RTX A6000 with batch size one. Latency is averaged
over 40 images after five warm-up images. Throughput is computed from
mean latency.}
\label{tab:inference_cost}
\small
\renewcommand{\arraystretch}{1.08}
\begin{tabular*}{\linewidth}{@{\extracolsep{\fill}}lcrrrr@{}}
\toprule
$T/n_{\max}$ & Method & NFE
& s/image $\downarrow$ & images/min $\uparrow$ & Peak GiB \\
\midrule
50/33 & FlowEdit & 132 & 4.50 & 13.3 & 16.97 \\
      & GRAPE    & 99  & \textbf{3.41} & \textbf{17.6} & 16.98 \\
\addlinespace[3pt]
15/10 & FlowEdit & 40 & 1.50 & 40.0 & 16.97 \\
      & GRAPE    & 30 & \textbf{1.18} & \textbf{51.1} & 16.98 \\
\bottomrule
\end{tabular*}
\end{table}
\section{Additional Quantitative Results}
\label{app:quantitative}

\subsection{Trade-offs with Additional Preservation Metrics}
\label{app:additional_preservation}

We complement Structure Distance with PSNR, LPIPS, MSE, and SSIM, computed
over regions outside the PIE-Bench edit masks. For each backbone, we plot
these preservation metrics against CLIP-T across the target-guidance sweep.
Higher PSNR and SSIM, and lower LPIPS and MSE, indicate better
preservation. The trade-off trends are broadly consistent with the main
results, although the relative gaps vary across metrics and backbones.
This agreement suggests that our findings are not specific to Structure
Distance.

\begin{figure}[h]
    \centering
    \includegraphics[width=0.9\linewidth]{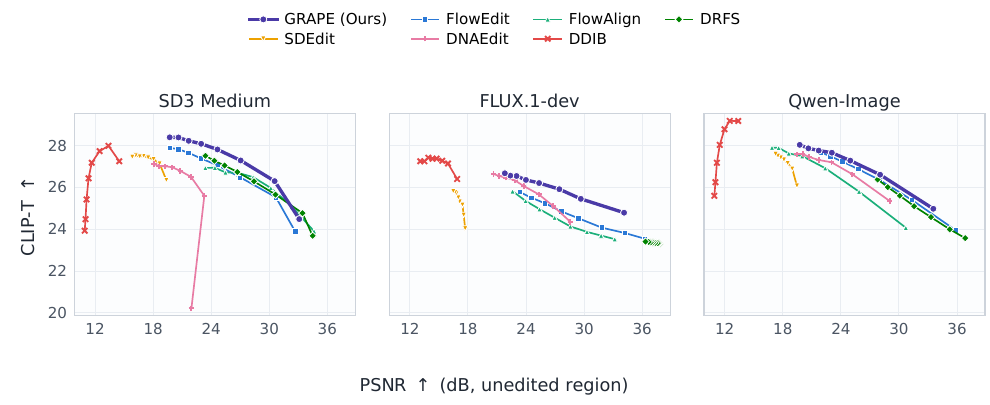}
    \caption{Trade-off between CLIP-T and PSNR.}
    \label{fig:additional_psnr}
\end{figure}

\begin{figure}[h]
    \centering
    \includegraphics[width=0.9\linewidth]{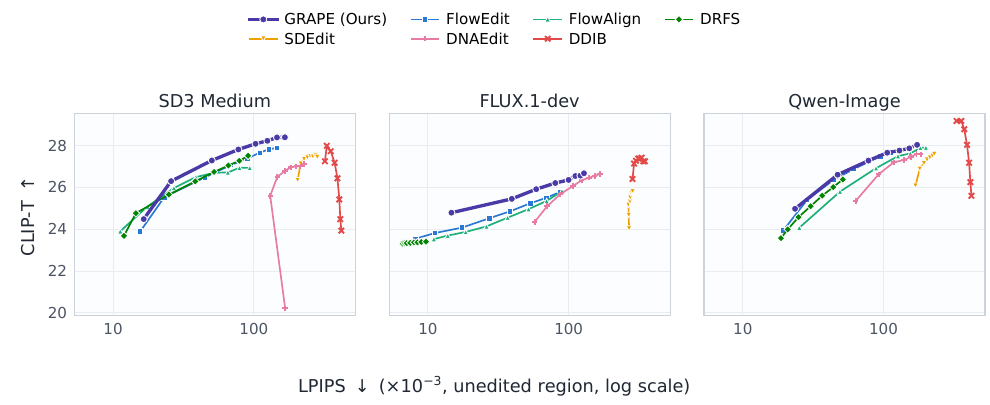}
    \caption{Trade-off between CLIP-T and LPIPS.}
    \label{fig:additional_lpips}
\end{figure}

\begin{figure}[h]
    \centering
    \includegraphics[width=0.9\linewidth]{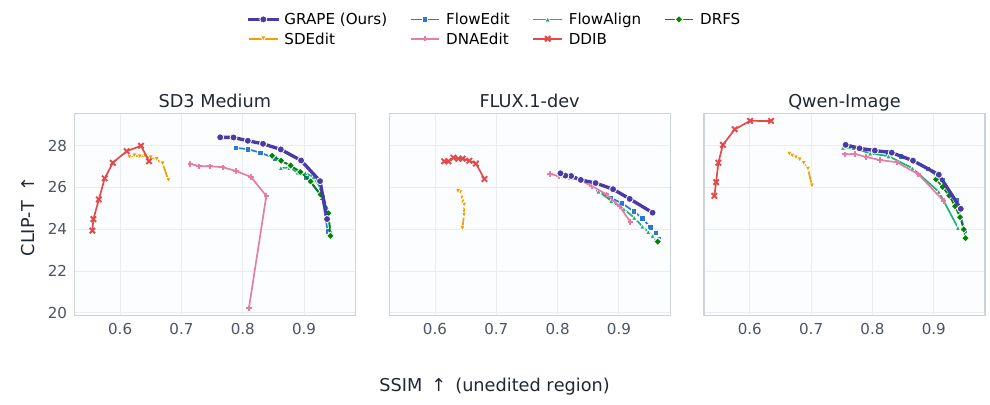}
    \caption{Trade-off between CLIP-T and SSIM.}
    \label{fig:additional_mse}
\end{figure}

\begin{figure}[H]
    \centering
    \includegraphics[width=0.9\linewidth]{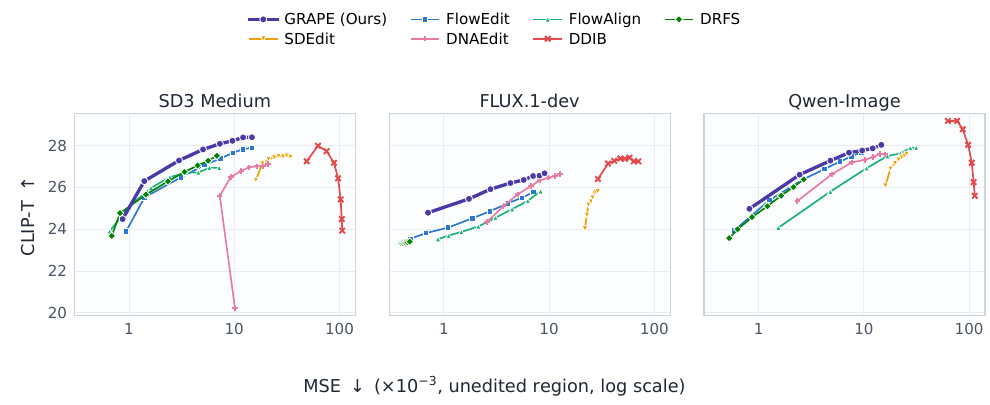}
    \caption{Trade-off between CLIP-T and MSE.}
    \label{fig:additional_ssim}
\end{figure}

\subsection{Perceptual and Human-Aligned Metrics Across Backbones}
\label{app:perceptual_metrics}

Tables~\ref{tab:perceptual_flux} and~\ref{tab:perceptual_qwen} report DreamSim
and EditHF at the selected operating points on FLUX.1-dev and Qwen-Image. On
both backbones, GRAPE attains the lowest Structure Distance and the highest
EditHF preservation and visual-quality scores, with EditHF alignment close to the
best method. On FLUX.1-dev it also has the lowest DreamSim, while on Qwen-Image
its DreamSim is comparable to FlowEdit and DRFS. The highest alignment scores
are obtained by FlowAlign, which on Qwen-Image does not reach the anchor and
shows substantially larger structural changes. DRFS is omitted on FLUX.1-dev,
as none of its configurations could be matched to the anchor on this
guidance-distilled backbone.

\begin{table}[!h]
    \centering
    \small
    \caption{
        \textbf{Perceptual and human-aligned evaluation on FLUX.1-dev.} Each
        method uses the configuration closest to the anchor CLIP-T of $25.75$.
        Structure Distance is reported in units of $10^{-3}$. EHF-A, EHF-P, and
        EHF-V denote EditHF alignment, preservation, and quality
        scores~\citep{xu2026edithf}. The entry marked with $^{*}$ does not reach the anchor within the evaluated guidance range and is reported at its closest configuration.
    }
    \label{tab:perceptual_flux}
    \setlength{\tabcolsep}{4pt}
    \renewcommand{\arraystretch}{0.95}
    \begin{tabular}{lcccccc}
        \toprule
        Method & CLIP-T & Structure $\downarrow$ & DreamSim $\downarrow$
        & EHF-A $\uparrow$ & EHF-P $\uparrow$ & EHF-V $\uparrow$ \\
        \midrule
        SDEdit       & 25.77 & 80.17 & 0.3605 & 47.71 & 36.32 & 36.93 \\
        DDIB$^{*}$   & 26.40 & 94.40 & 0.4864 & 47.58 & 35.84 & 35.39 \\
        FlowEdit     & 25.77 & 21.76 & 0.1718 & 52.07 & 48.69 & 48.16 \\
        DNAEdit      & 25.67 & 18.02 & 0.1882 & 51.70 & 46.29 & 45.87 \\
        FlowAlign    & 25.82 & 24.74 & 0.1836 & \textbf{52.38} & 47.91 & 47.34 \\
        GRAPE (Ours) & 25.91 & \textbf{9.30} & \textbf{0.0972} & 52.14 & \textbf{54.41} & \textbf{51.41} \\
        \bottomrule
    \end{tabular}
\end{table}

\begin{table}[!ht]
    \centering
    \small
    \caption{
        \textbf{Perceptual and human-aligned evaluation on Qwen-Image.} Each
        method uses the configuration closest to the anchor CLIP-T of $26.5$.
        Structure Distance is reported in units of $10^{-3}$. Entries marked with $^{*}$ do not reach the anchor within the evaluated guidance range and are reported at their closest configuration.
    }
    \label{tab:perceptual_qwen}
    \setlength{\tabcolsep}{4pt}
    \renewcommand{\arraystretch}{0.95}
    \begin{tabular}{lcccccc}
        \toprule
        Method & CLIP-T & Structure $\downarrow$ & DreamSim $\downarrow$
        & EHF-A $\uparrow$ & EHF-P $\uparrow$ & EHF-V $\uparrow$ \\
        \midrule
        SDEdit$^{*}$    & 26.89 & 45.18  & 0.2539 & 51.35 & 42.57 & 43.81 \\
        DDIB            & 26.25 & 261.91 & 0.6292 & 46.11 & 35.54 & 32.52 \\
        FlowEdit        & 26.35 & 7.65   & 0.0962 & 52.49 & 54.08 & 51.56 \\
        DNAEdit         & 26.63 & 17.01  & 0.1634 & 52.69 & 48.69 & 48.33 \\
        FlowAlign$^{*}$ & 26.92 & 30.05  & 0.2513 & \textbf{53.01} & 48.72 & 47.59 \\
        DRFS            & 26.38 & 7.51   & \textbf{0.0906} & 52.59 & 54.37 & 51.73 \\
        GRAPE (Ours)    & 26.61 & \textbf{7.27} & 0.0965 & 52.84 & \textbf{54.58} & \textbf{51.80} \\
        \bottomrule
    \end{tabular}
\end{table}

We also report TPIPS~\citep{wang2026many} over the full image (TPIPS-a) and over the unedited regions (TPIPS-bg), where lower is better
(Tables~\ref{tab:tpips_sd3}, \ref{tab:tpips_flux}, and~\ref{tab:tpips_qwen}).
GRAPE attains the lowest TPIPS-a on SD3 Medium and FLUX.1-dev and the lowest
TPIPS-bg on FLUX.1-dev, while DRFS is marginally lower in TPIPS-bg on SD3
Medium. On Qwen-Image, FlowEdit and DRFS obtain slightly lower values than
GRAPE, with small differences. TPIPS thus supports the preservation trends on
SD3 Medium and FLUX.1-dev, without a uniform advantage across backbones.

\begin{table}[!ht]
    \centering
    \small
    \caption{
        \textbf{TPIPS evaluation on SD3 Medium.} Each method uses the
        configuration closest to the anchor CLIP-T of $26.5$. TPIPS-a is
        measured over the full image and TPIPS-bg over the unedited regions,
        and lower is better.
    }
    \label{tab:tpips_sd3}
    \setlength{\tabcolsep}{8pt}
    \renewcommand{\arraystretch}{0.95}
    \begin{tabular}{lccc}
        \toprule
        Method & CLIP-T & TPIPS-a $\downarrow$ & TPIPS-bg $\downarrow$ \\
        \midrule
        SDEdit       & 26.35 & 0.2795 & 0.2110 \\
        DDIB         & 26.43 & 0.4925 & 0.3564 \\
        FlowEdit     & 26.48 & 0.1557 & 0.0777 \\
        DNAEdit      & 26.50 & 0.2793 & 0.1821 \\
        FlowAlign    & 26.49 & 0.1814 & 0.0969 \\
        DRFS         & 26.29 & 0.1316 & \textbf{0.0665} \\
        GRAPE (Ours) & 26.56 & \textbf{0.1295} & 0.0668 \\
        \bottomrule
    \end{tabular}
\end{table}

\begin{table}[!ht]
    \centering
    \small
    \caption{
        \textbf{TPIPS evaluation on FLUX.1-dev.} Each method uses the configuration
        closest to the anchor CLIP-T of $25.75$. The entry marked with $^{*}$ does
        not reach the anchor within the evaluated guidance range and is reported at
        its closest configuration. DRFS is omitted on this backbone, as none of its
        configurations could be matched to the anchor.
    }
    \label{tab:tpips_flux}
    \setlength{\tabcolsep}{8pt}
    \renewcommand{\arraystretch}{0.95}
    \begin{tabular}{lccc}
        \toprule
        Method & CLIP-T & TPIPS-a $\downarrow$ & TPIPS-bg $\downarrow$ \\
        \midrule
        SDEdit           & 25.77 & 0.3339 & 0.2357 \\
        DDIB$^{\dagger}$ & 26.40 & 0.4293 & 0.2869 \\
        FlowEdit         & 25.77 & 0.1842 & 0.0984 \\
        DNAEdit          & 25.67 & 0.2060 & 0.1217 \\
        FlowAlign        & 25.82 & 0.2012 & 0.1116 \\
        GRAPE (Ours)     & 25.91 & \textbf{0.1128} & \textbf{0.0644} \\
        \bottomrule
    \end{tabular}
\end{table}

\begin{table}[!ht]
    \centering
    \small
    \caption{
        \textbf{TPIPS evaluation on Qwen-Image.} Each method uses the configuration
        closest to the anchor CLIP-T of $26.5$. Entries marked with $^{\dagger}$ do not
        reach the anchor within the evaluated guidance range and are reported at
        their closest configuration.
    }
    \label{tab:tpips_qwen}
    \setlength{\tabcolsep}{8pt}
    \renewcommand{\arraystretch}{0.95}
    \begin{tabular}{lccc}
        \toprule
        Method & CLIP-T & TPIPS-a $\downarrow$ & TPIPS-bg $\downarrow$ \\
        \midrule
        SDEdit$^{\dagger}$    & 26.89 & 0.2463 & 0.1568 \\
        DDIB                  & 26.25 & 0.5303 & 0.3883 \\
        FlowEdit              & 26.35 & 0.1230 & \textbf{0.0661} \\
        DNAEdit               & 26.63 & 0.1900 & 0.1164 \\
        FlowAlign$^{\dagger}$ & 26.92 & 0.2564 & 0.1487 \\
        DRFS                  & 26.38 & \textbf{0.1203} & 0.0670 \\
        GRAPE (Ours)          & 26.61 & 0.1250 & 0.0682 \\
        \bottomrule
    \end{tabular}
\end{table}

\subsection{Sensitivity to the Starting Noise Level}
\label{app:starting_noise}

We evaluate editing that starts at progressively higher noise levels
on SD3 by fixing $T=50$ and increasing $n_{\max}$ from 33 to 50.
Table~\ref{tab:starting_noise} reports CLIP-T and Structure Distance
at the selected operating points. Increasing $n_{\max}$ also increases
the number of editing updates.

At every reported setting, GRAPE achieves lower Structure Distance
with comparable or higher CLIP-T. The operating points are not equally
matched in editing strength, particularly at $n_{\max}=40$.
At $n_{\max}=T=50$, however, CLIP-T is nearly identical at 27.64 and
27.66, while Structure Distance is 85.60 for FlowEdit and 19.12 for
GRAPE. This comparison supports the preservation advantage of GRAPE
even when editing starts from pure noise.

\begin{table}[t]
\centering
\caption{\textbf{Editing from higher starting noise levels on SD3.}
We fix $T=50$ and vary $n_{\max}$. CLIP-T and Structure Distance
are reported together for each method at its selected operating point.
SD is in units of $10^{-3}$.}
\label{tab:starting_noise}
\small
\renewcommand{\arraystretch}{1.08}
\begin{tabular*}{0.9\linewidth}{@{\extracolsep{\fill}}crrrr@{}}
\toprule
& \multicolumn{2}{c}{FlowEdit} & \multicolumn{2}{c}{GRAPE} \\
\cmidrule(lr){2-3}\cmidrule(l){4-5}
$n_{\max}$ & CLIP-T $\uparrow$ & SD $\downarrow$
           & CLIP-T $\uparrow$ & SD $\downarrow$ \\
\midrule
33 & 26.48 & 10.99 & 26.57 & 6.54 \\
40 & 26.19 & 13.03 & 26.88 & 8.19 \\
45 & 26.88 & 32.02 & 27.03 & 9.88 \\
50 & 27.64 & 85.60 & 27.66 & 19.12 \\
\bottomrule
\end{tabular*}
\end{table}

\begin{figure}[t]
    \centering
    \begin{minipage}[t]{0.32\linewidth}
        \centering
        \includegraphics[width=\linewidth]{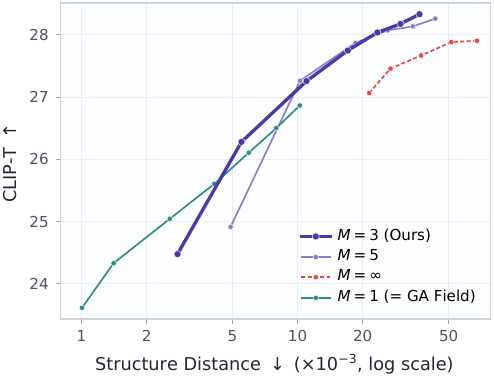}
        \par\smallskip
        \small (a) SD3 Medium
    \end{minipage}\hfill
    \begin{minipage}[t]{0.32\linewidth}
        \centering
        \includegraphics[width=\linewidth]{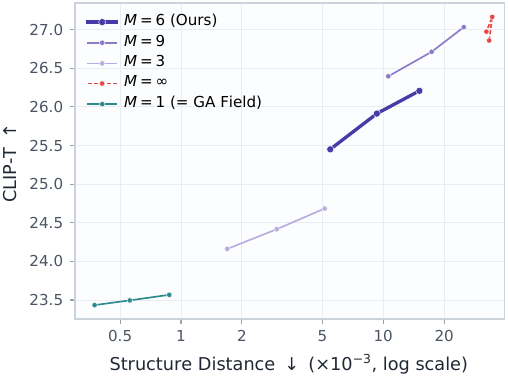}
        \par\smallskip
        \small (b) FLUX.1-dev
    \end{minipage}\hfill
    \begin{minipage}[t]{0.32\linewidth}
        \centering
        \includegraphics[width=\linewidth]{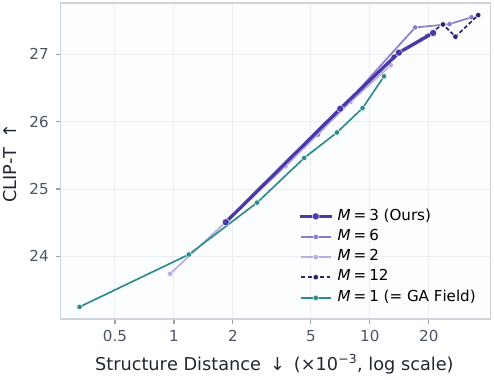}
        \par\smallskip
        \small (c) Qwen-Image
    \end{minipage}
    \caption{\textbf{Sensitivity to the maximum step multiplier.}
    Each panel shows the CLIP-T and Structure Distance trade-off across
    target-guidance settings for the evaluated values of $M$. The cap
    limits the application length to $M\ell_i$ at each step.}
    \label{fig:cap_sweeps}

    \vspace{1.2em}

    \begin{minipage}[c]{0.36\linewidth}
        \centering
        \includegraphics[width=\linewidth]{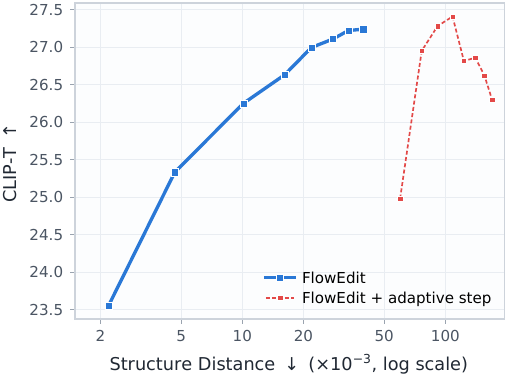}
    \end{minipage}\hfill
    \begin{minipage}[c]{0.6\linewidth}
        \caption{\textbf{Adaptive integration applied to FlowEdit on SD3.}
        Curves plot CLIP-T against Structure Distance across the
        target-guidance sweep. The adaptive variant uses~$M{=}3$.}
        \label{fig:flowedit_adaptive}
    \end{minipage}
\end{figure}

We also report the sensitivity of GRAPE to the maximum step multiplier
$M$ in Figure~\ref{fig:cap_sweeps}, and the effect of applying the same
adaptive integration rule to FlowEdit in Figure~\ref{fig:flowedit_adaptive}.

\subsection{Reverse-Edit Evaluation}
\label{app:reverse_edit}

We evaluate round-trip consistency on all 700 images by editing each result back
toward its source prompt and comparing the reconstruction with the original
source (Tables~\ref{tab:reverse_sd3}, \ref{tab:reverse_flux},
and~\ref{tab:reverse_qwen}). Forward CLIP-T indicates the strength of the initial
edit. GRAPE attains the lowest Structure Distance on all three backbones and the
best scores on all four metrics on FLUX.1-dev. On SD3 Medium it also has the
lowest LPIPS, while FlowAlign is slightly higher in PSNR and SSIM, and on
Qwen-Image it has the highest PSNR, while FlowEdit has slightly better LPIPS and
SSIM.

\begin{table}[!ht]
    \centering
    \small
    \caption{
        \textbf{Reverse-edit reconstruction on SD3 Medium.} Each image is
        edited with the target prompt and then edited back with the source
        prompt, and the result is compared with the source image. Forward
        CLIP-T reports the alignment of the intermediate edit, measured at the
        configuration closest to the anchor CLIP-T of $26.5$. Structure
        Distance is reported in units of $10^{-3}$.
    }
    \label{tab:reverse_sd3}
    \setlength{\tabcolsep}{6pt}
    \renewcommand{\arraystretch}{0.95}
    \begin{tabular}{lccccc}
        \toprule
        Method & Forward CLIP-T & Structure $\downarrow$ & PSNR $\uparrow$
        & LPIPS $\downarrow$ & SSIM $\uparrow$ \\
        \midrule
        SDEdit       & 26.35 & 111.16 & 12.06 & 0.4905 & 0.3714 \\
        DDIB         & 26.43 & 278.84 & 7.85  & 0.6649 & 0.3183 \\
        FlowEdit     & 26.48 & 17.34  & 20.90 & 0.1286 & 0.7774 \\
        DNAEdit      & 26.50 & 45.42  & 17.35 & 0.2917 & 0.6371 \\
        FlowAlign    & 26.49 & 11.93  & \textbf{24.15} & 0.0941 & \textbf{0.8235} \\
        DRFS         & 26.29 & 13.63  & 21.91 & 0.1144 & 0.7873 \\
        GRAPE (Ours) & 26.56 & \textbf{8.97} & 23.75 & \textbf{0.0869} & 0.8169 \\
        \bottomrule
    \end{tabular}
\end{table}

\begin{table}[!ht]
    \centering
    \small
    \caption{
        \textbf{Reverse-edit reconstruction on FLUX.1-dev.} Forward CLIP-T is
        measured at the configuration closest to the anchor CLIP-T of $25.75$, and
        Structure Distance is reported in units of $10^{-3}$. Entries marked with
        $^{*}$ do not reach the anchor within the evaluated guidance range and are
        reported at their closest configuration. DRFS is omitted on this backbone,
        as none of its configurations could be matched to the anchor.
    }
    \label{tab:reverse_flux}
    \setlength{\tabcolsep}{6pt}
    \renewcommand{\arraystretch}{0.95}
    \begin{tabular}{lccccc}
        \toprule
        Method & Forward CLIP-T & Structure $\downarrow$ & PSNR $\uparrow$
        & LPIPS $\downarrow$ & SSIM $\uparrow$ \\
        \midrule
        SDEdit              & 25.82 & 111.29 & 11.79 & 0.5133 & 0.3985 \\
        DDIB$^{\dagger}$    & 26.40 & 164.13 & 13.05 & 0.6096 & 0.4294 \\
        FlowEdit            & 25.77 & 37.57  & 17.02 & 0.2297 & 0.6811 \\
        DNAEdit$^{\dagger}$ & 26.47 & 40.26  & 17.42 & 0.2616 & 0.6558 \\
        FlowAlign           & 25.82 & 40.96  & 16.79 & 0.2266 & 0.6965 \\
        GRAPE (Ours)        & 25.91  & \textbf{19.27} & \textbf{20.64} & \textbf{0.1752} & \textbf{0.7144} \\
        \bottomrule
    \end{tabular}
\end{table}

\begin{table}[!ht]
    \centering
    \small
    \caption{
        \textbf{Reverse-edit reconstruction on Qwen-Image.} Forward CLIP-T is
        measured at the configuration closest to the anchor CLIP-T of $26.5$, and
        Structure Distance is reported in units of $10^{-3}$. Entries marked with
        $^{*}$ do not reach the anchor within the evaluated guidance range and are
        reported at their closest configuration.
    }    \label{tab:reverse_qwen}
    \setlength{\tabcolsep}{6pt}
    \renewcommand{\arraystretch}{0.95}
    \begin{tabular}{lccccc}
        \toprule
        Method & Forward CLIP-T & Structure $\downarrow$ & PSNR $\uparrow$
        & LPIPS $\downarrow$ & SSIM $\uparrow$ \\
        \midrule
        SDEdit$^{\dagger}$    & 26.89 & 79.50  & 12.84 & 0.4027 & 0.4387 \\
        DDIB                  & 26.25 & 271.45 & 8.20  & 0.6677 & 0.3228 \\
        FlowEdit              & 26.35 & 13.22  & 21.37 & \textbf{0.1287} & \textbf{0.7960} \\
        DNAEdit               & 26.63 & 23.58  & 19.88 & 0.2124 & 0.7413 \\
        FlowAlign$^{\dagger}$ & 26.92 & 35.27  & 18.57 & 0.2032 & 0.7405 \\
        DRFS                  & 26.38 & 14.15  & 21.17 & 0.1504 & 0.7685 \\
        GRAPE (Ours)          & 26.61 & \textbf{12.35} & \textbf{21.62} & 0.1380 & 0.7826 \\
        \bottomrule
    \end{tabular}
\end{table}

\clearpage
\section{Additional Qualitative Results}
\label{app:qualitative}

\begin{figure}[h]
    \centering
    \includegraphics[width=1.0\linewidth]{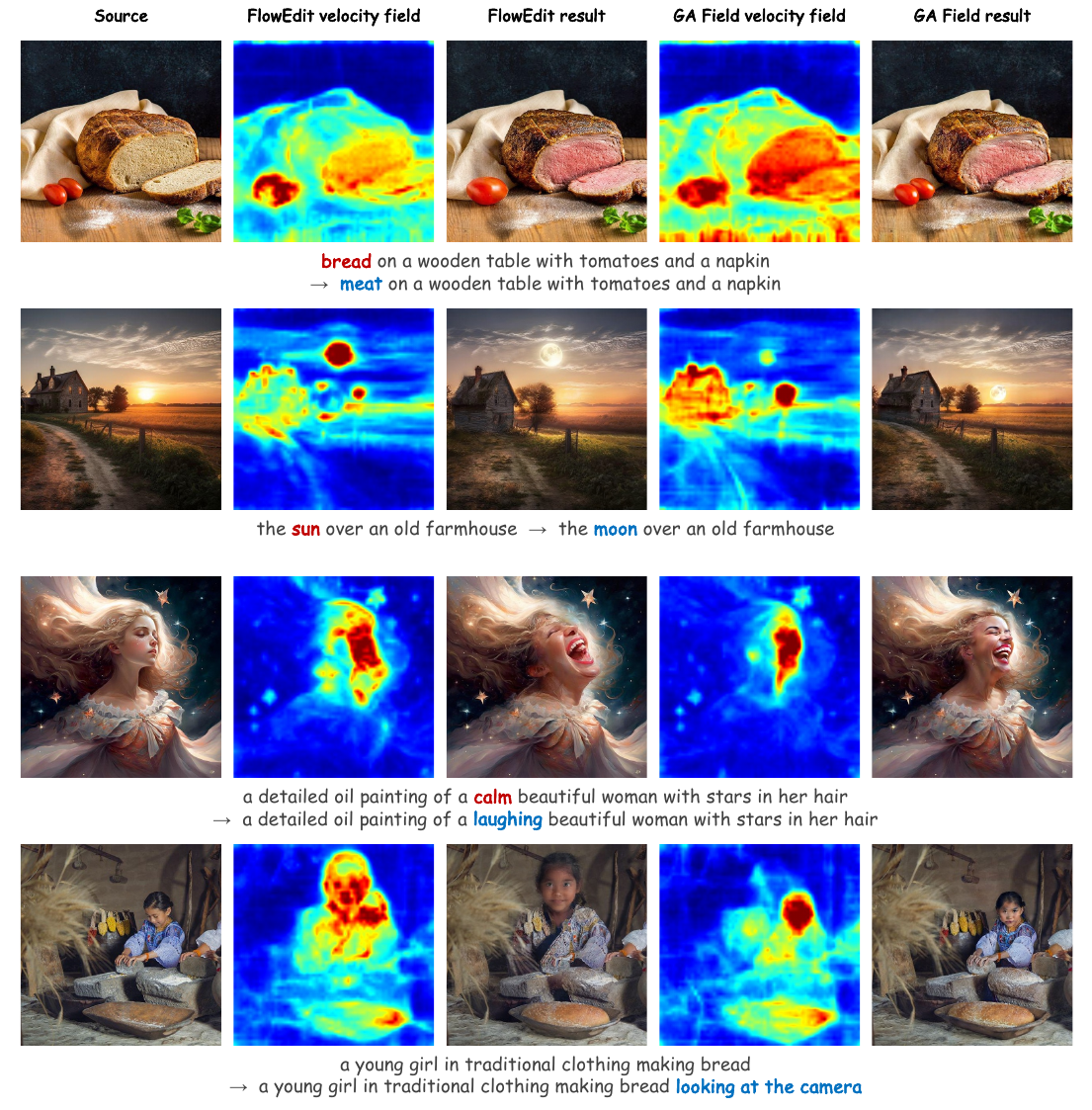}
    \caption{\textbf{Qualitative visualization of editing-field responses.}
        For each example, we show the source image, the FlowEdit response map and
        result, and the GA-field response map and result. The maps illustrate where
        each field responds to the requested edit. In these examples, the GA field
        more selectively emphasizes edit-relevant regions, while its outputs retain
        more of the surrounding source content.}
    \label{fig:Fig15}
\end{figure}

\begin{figure}
    \centering
    \includegraphics[width=1.0\linewidth]{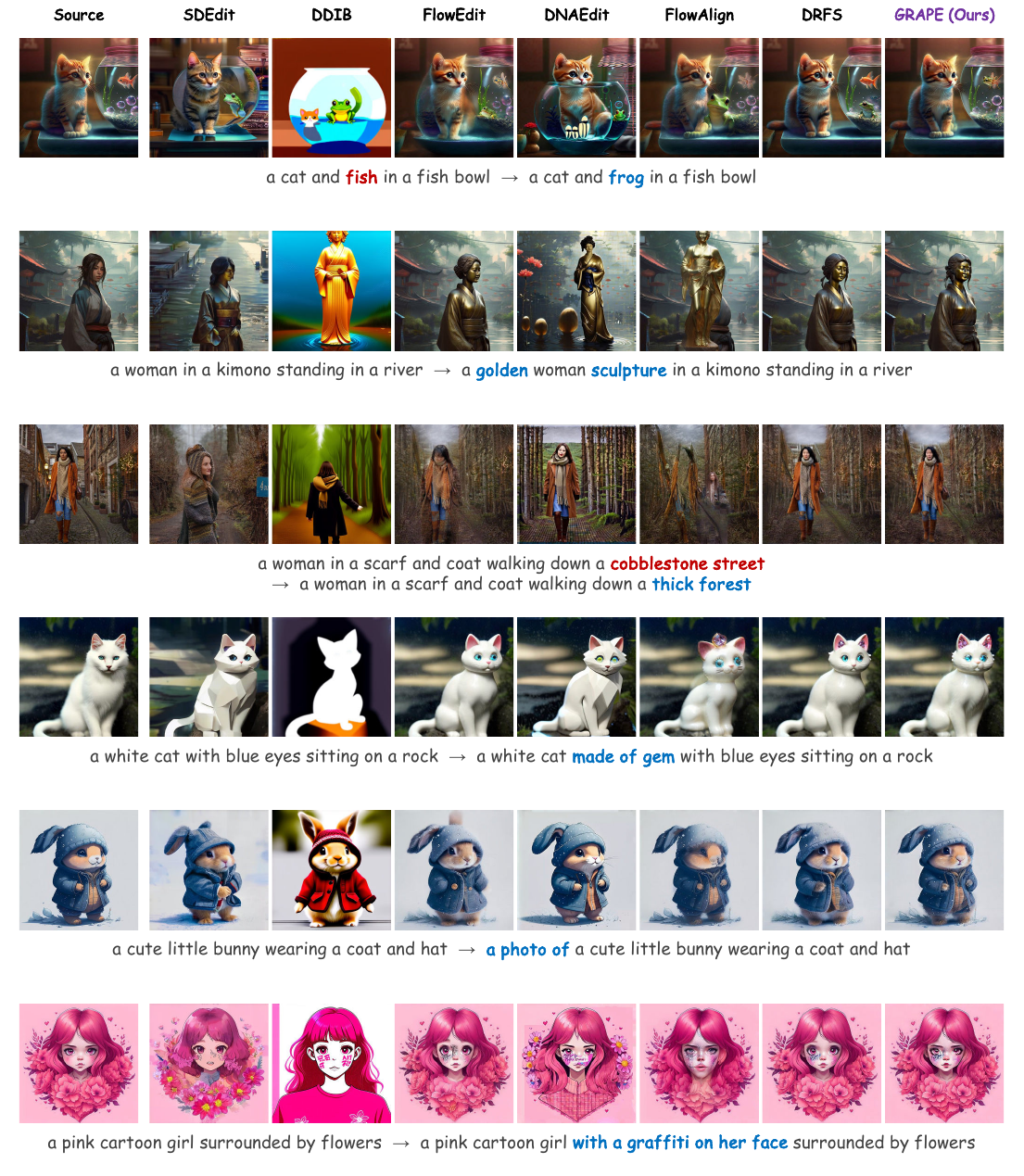}
    \caption{\textbf{Additional qualitative results on SD3 Medium.}
    Columns show the source image and outputs from SDEdit, DDIB, FlowEdit,
    DNAEdit, FlowAlign, DRFS, and GRAPE, in order.}
    \label{fig:Fig16}
\end{figure}

\begin{figure}
    \centering
    \includegraphics[width=1.0\linewidth]{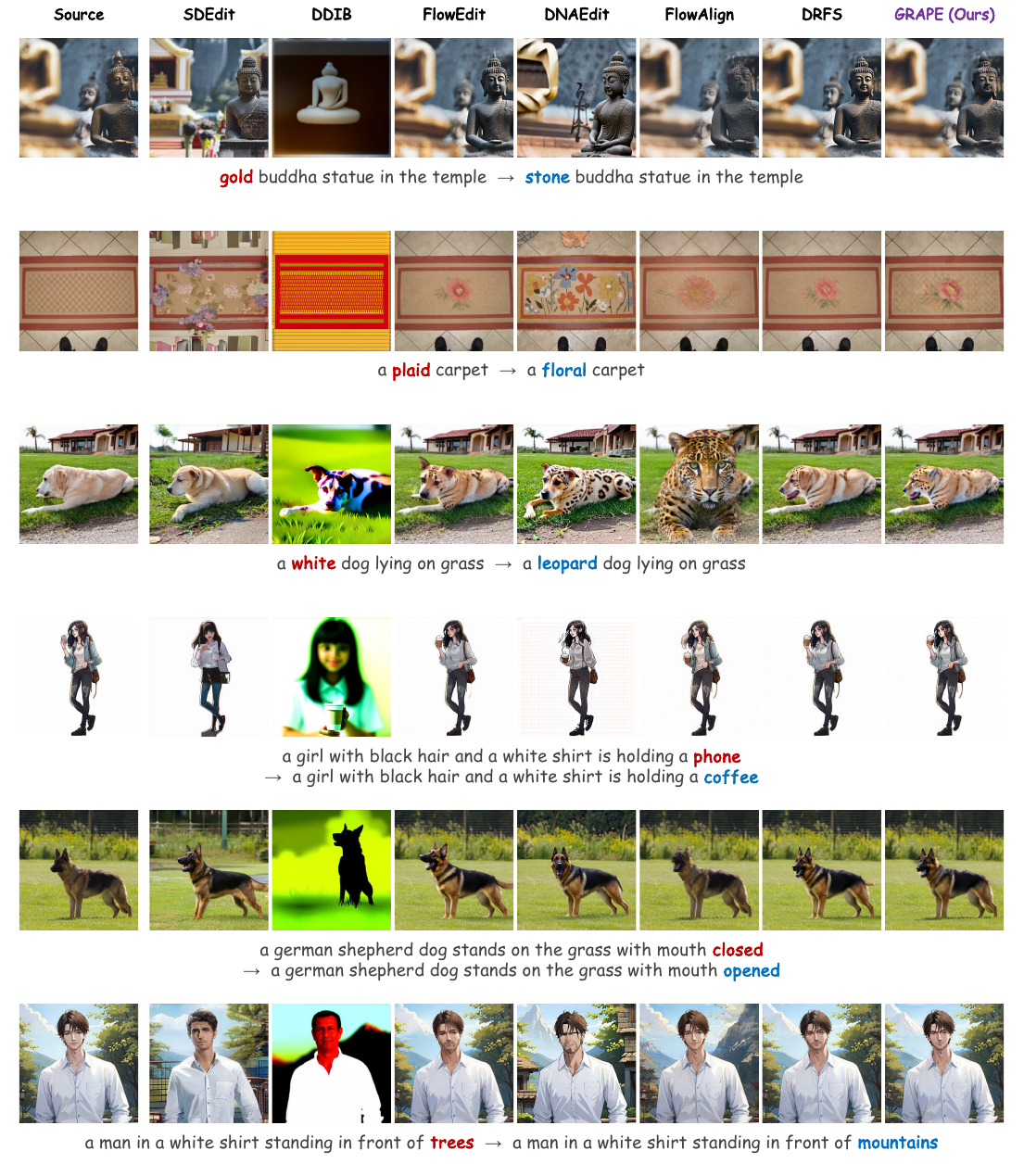}
    \caption{\textbf{Additional qualitative results on SD3 Medium.}
    Columns show the source image and outputs from SDEdit, DDIB, FlowEdit,
    DNAEdit, FlowAlign, DRFS, and GRAPE, in order.}
    \label{fig:Fig21}
\end{figure}

\begin{figure}
    \centering
    \includegraphics[width=1.0\linewidth]{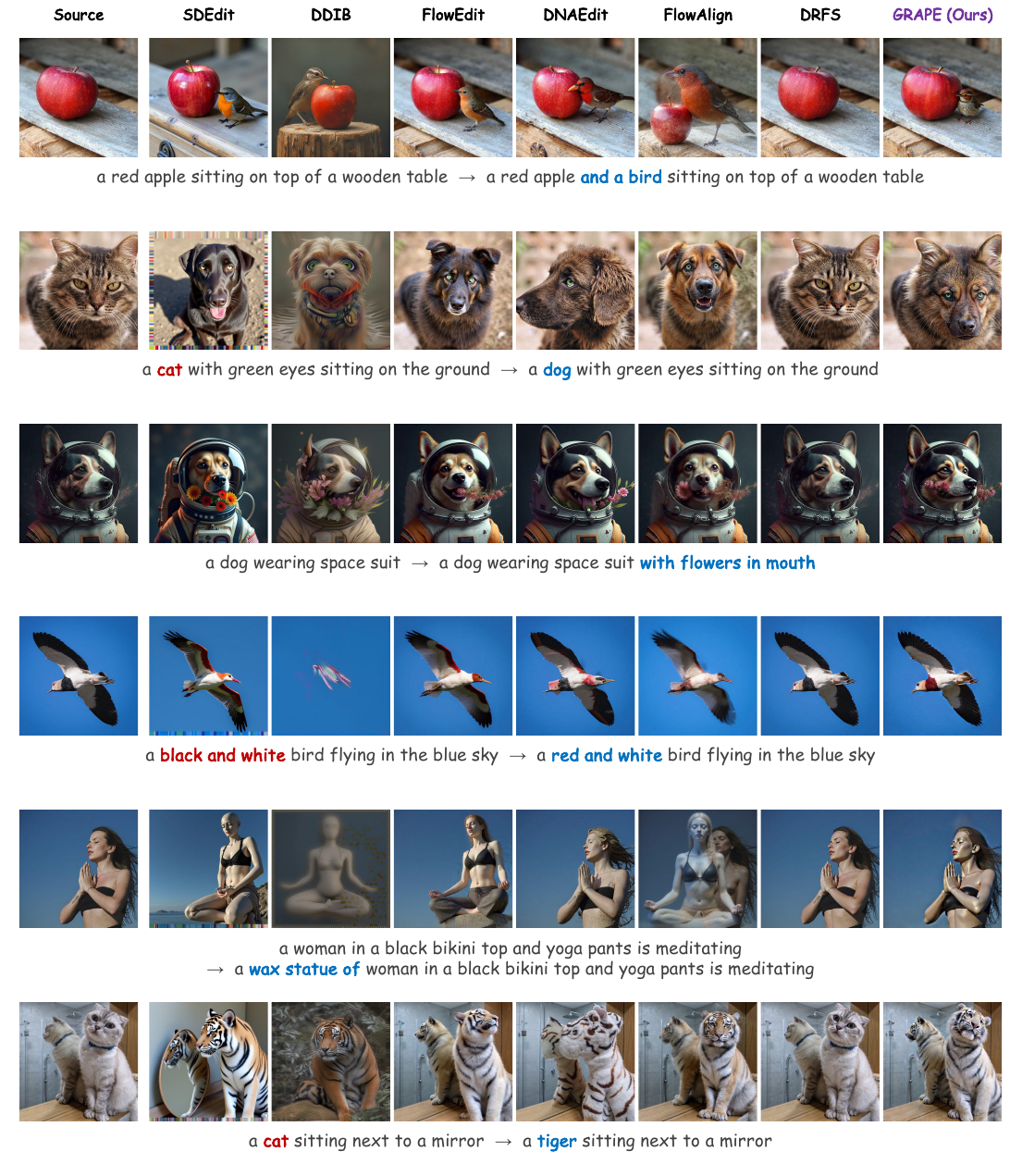}
    \caption{\textbf{Additional qualitative results on FLUX.1-dev.}
    Columns show the source image and outputs from SDEdit, DDIB, FlowEdit,
    DNAEdit, FlowAlign, DRFS, and GRAPE, in order.}
    \label{fig:Fig22}
\end{figure}

\begin{figure}
    \centering
    \includegraphics[width=1.0\linewidth]{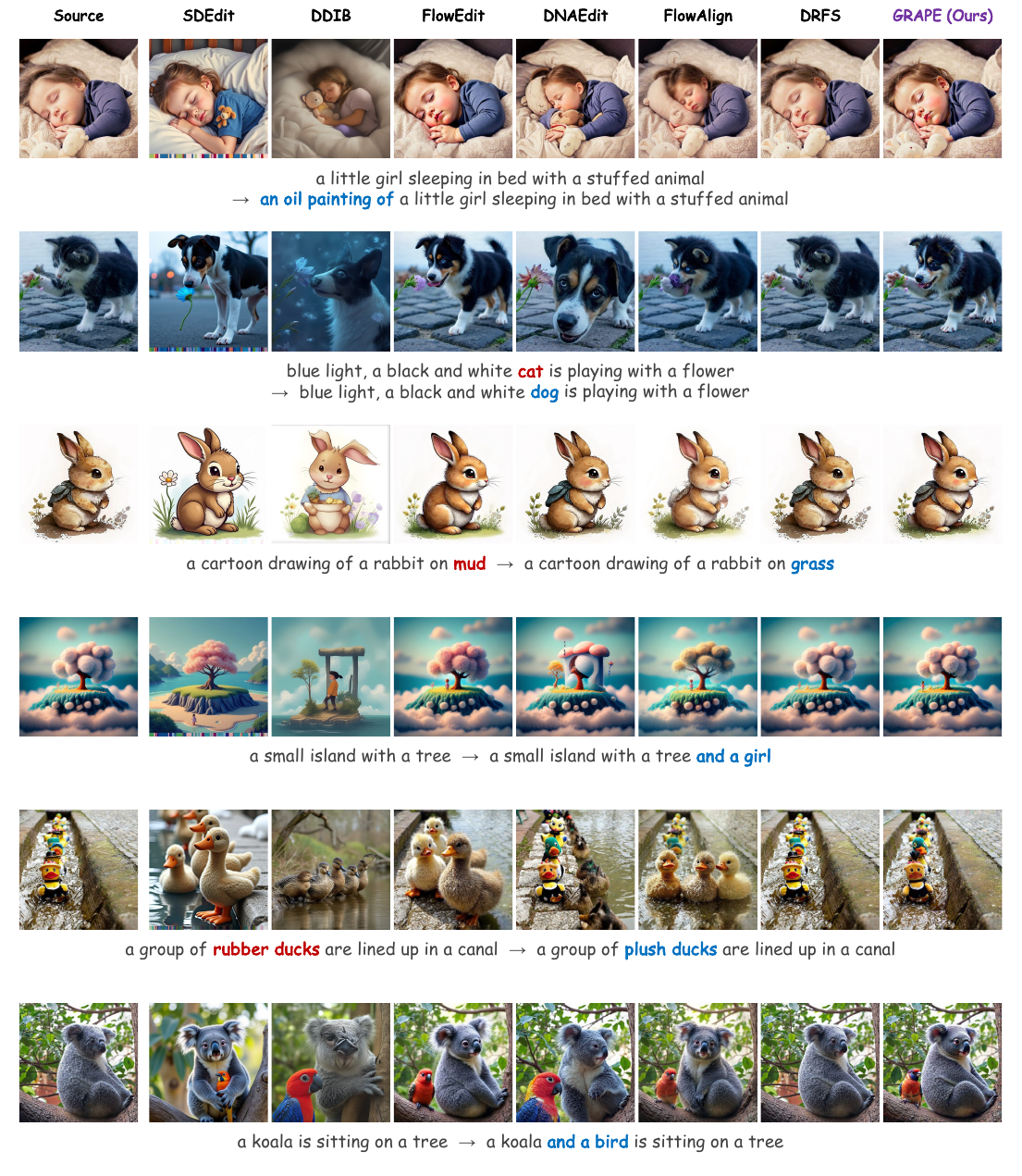}
    \caption{\textbf{Additional qualitative results on FLUX.1-dev.}
    Columns show the source image and outputs from SDEdit, DDIB, FlowEdit,
    DNAEdit, FlowAlign, DRFS, and GRAPE, in order.}
    \label{fig:Fig23}
\end{figure}

\begin{figure}
    \centering
    \includegraphics[width=1.0\linewidth]{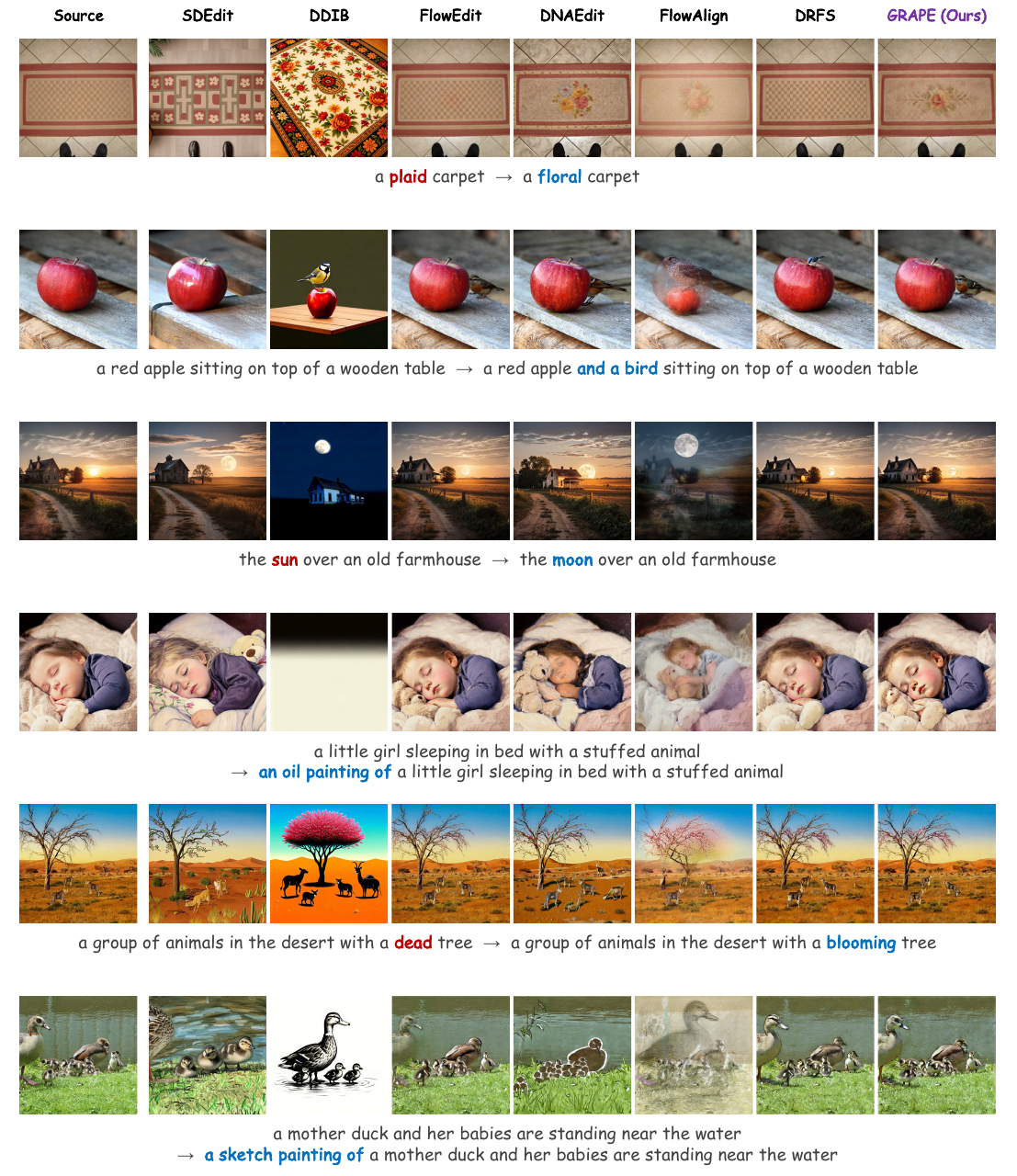}
    \caption{\textbf{Additional qualitative results on Qwen-Image.}
    Columns show the source image and outputs from SDEdit, DDIB, FlowEdit,
    DNAEdit, FlowAlign, DRFS, and GRAPE, in order.}
    \label{fig:Fig24}
\end{figure}

\begin{figure}
    \centering
    \includegraphics[width=1.0\linewidth]{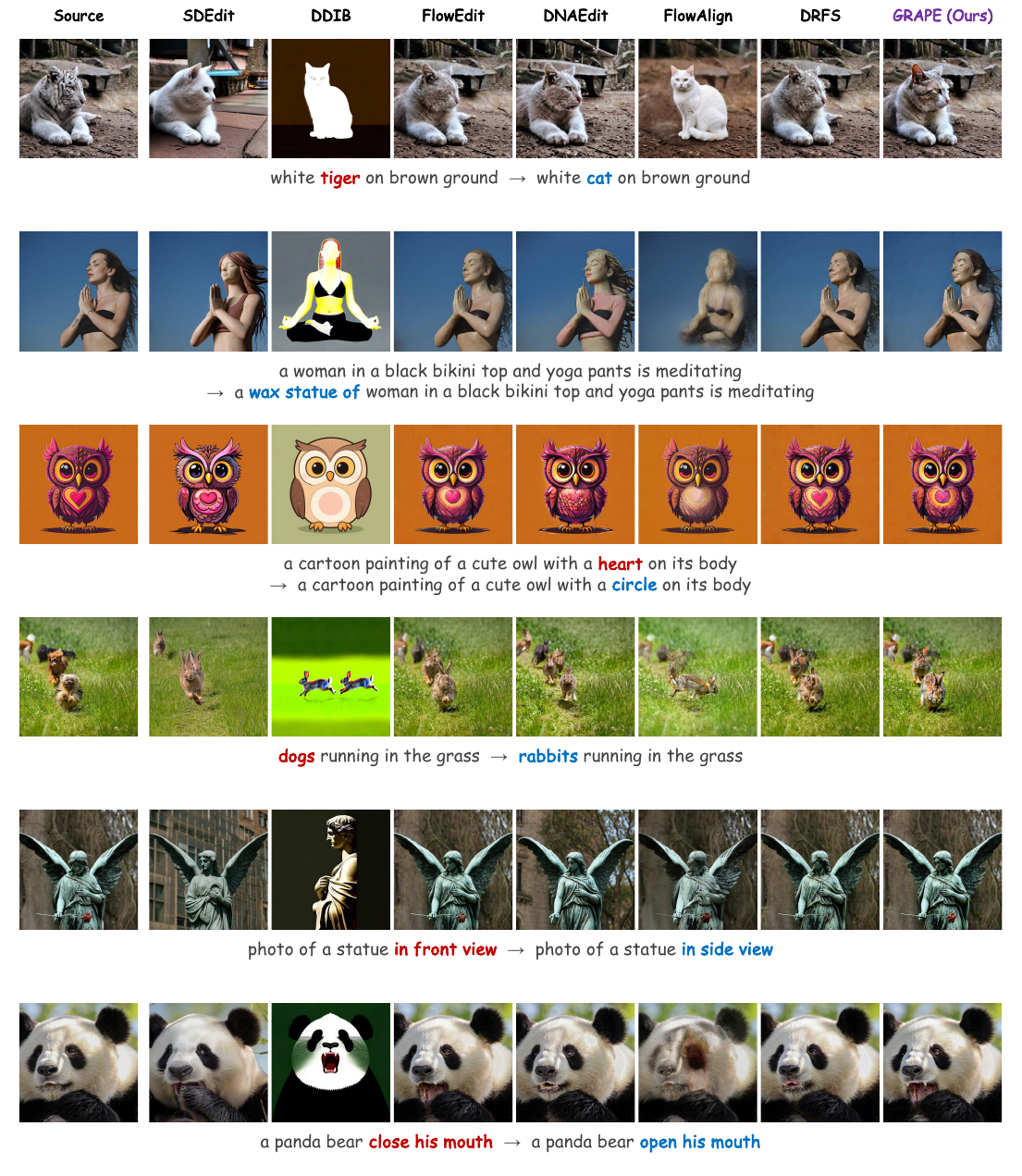}
    \caption{\textbf{Additional qualitative results on Qwen-Image.}
    Columns show the source image and outputs from SDEdit, DDIB, FlowEdit,
    DNAEdit, FlowAlign, DRFS, and GRAPE, in order.}
    \label{fig:Fig25}
\end{figure}

\begin{figure}[t]
    \centering
    \includegraphics[width=\linewidth]{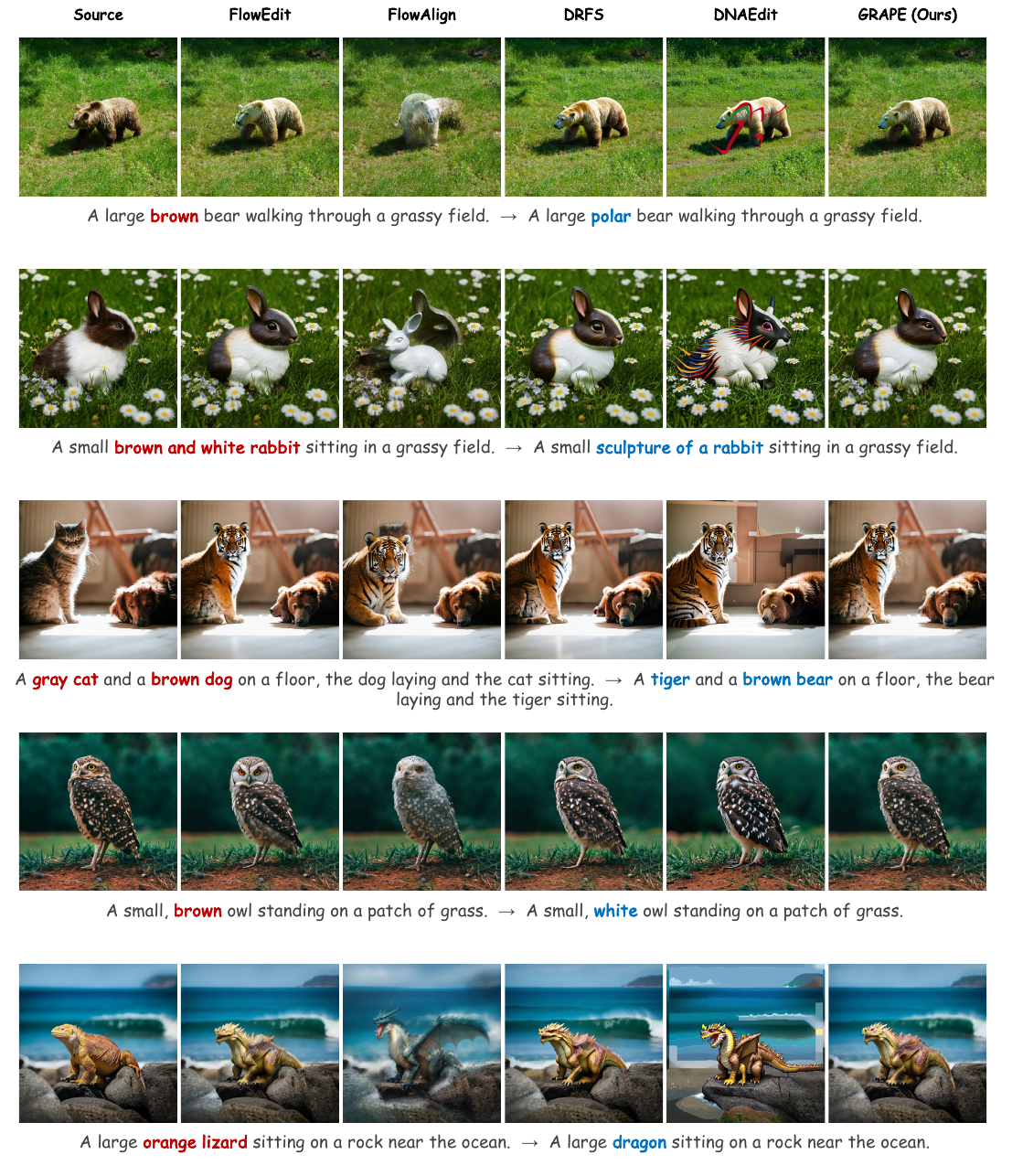}
    \caption{\textbf{Qualitative results at $1024\times1024$ resolution.}
    Each example shows the source image and editing results from the
    compared methods.}
    \label{fig:Fig26}
\end{figure}

\end{document}